%% file: main.tex
\documentclass[10pt,twocolumn,letterpaper]{article}
\usepackage[pagenumbers]{cvpr}
\input{preamble}

\definecolor{linkblue}{rgb}{0.21,0.49,0.74}
\usepackage[pagebackref,breaklinks,colorlinks,allcolors=linkblue]{hyperref}

\title{Fast Inference, Better Generalization:\\
Region-Aware Supervision for World Action Models}

\author{
Xiaoyang Liu$^{1,3,}$\thanks{Equal contribution.} \quad
Xi Ye$^{1,2,}$\footnotemark[1] \quad
Mengfei Xia$^{2}$ \quad
Jun Zhu$^{1}$\\
$^{1}$Tsinghua University \qquad $^{2}$Ant Group\\
$^{3}$University of the Chinese Academy of Sciences
}

\hypersetup{
  pdftitle={Fast Inference, Better Generalization: Region-Aware Supervision for World Action Models},
  pdfauthor={Xiaoyang Liu, Xi Ye, Mengfei Xia, Jun Zhu},
  pdfsubject={RAS-WAM: Region-Aware Supervised World Action Model}
}

\begin{document}
\maketitle

\input{sec/0_abstract}
\input{sec/1_intro}
\input{sec/fig_lqg_overview}
\input{sec/2_related}
\input{sec/3_method}

\input{sec/4_experiments}
\input{sec/5_analysis}

\input{sec/6_conclusion}

\input{sec/llm_usage}

{
\small
\bibliographystyle{ieeenat_fullname}
\bibliography{main}
}

\input{sec/X_suppl}

\end{document}

%% file: preamble.tex
\newcommand{\method}{RAS-WAM\xspace}
\newcommand{\methodfullname}{Region-Aware Supervised World Action Model\xspace}

%% file: sec/0_abstract.tex
\begin{abstract}
Fast-WAM enables efficient robot control without generating future videos at inference, but exhibits weaker generalization than future-conditioned and joint-prediction variants on more challenging benchmarks such as LIBERO-Plus.
We investigate a possible representation bottleneck through a controlled linear--quadratic--Gaussian (LQG) abstraction of Context learning.
Within this bottleneck, action-relevant and nuisance information compete for capacity; emphasizing relevant future targets reduces action error.
Inspired by this finding, we introduce \methodfullname (\method), which reweights region-normalized video velocity losses using task masks only during training.
At a regional weight of $0.75$, \method improves success rates on LIBERO-Plus and five-task RoboTwin by 8.42 and 4.40 percentage points, respectively, with unchanged model size and inference computation.
Video diagnostics show that better control need not coincide with better future video fidelity.
\end{abstract}

%% file: sec/1_intro.tex
\section{Introduction}
\label{sec:introduction}

Video-based world action models (WAMs) couple future video prediction with executable robot actions~\cite{shen2026survey,lu2026survey}.
Video pretraining equips these models with temporal and interaction priors that transfer to robot control~\cite{feng2025vidar,ye2026dreamzero}.

Compared with conventional vision--language--action (VLA) policies, which primarily map visual observations and language instructions to motor commands~\cite{kim2024openvla}, WAMs explicitly learn temporal evolution through future video prediction.
This provides dense signals about motion and interaction beyond individual action labels and enables learning from videos without robot action annotations.
Recent systems demonstrate generalization to new tasks and visual environments, as well as transfer across robot embodiments~\cite{feng2025vidar,ye2026dreamzero}.

Three representative interfaces connect video prediction to actions.
\textbf{Joint-prediction WAMs}, such as DreamZero~\cite{ye2026dreamzero}, generate future video and actions through interacting prediction branches.
\textbf{Future-conditioned WAMs}, such as Vidar~\cite{feng2025vidar}, first generate future frames or video latents, then use an inverse dynamics model (IDM) to infer actions.
\textbf{Context-based WAMs}, exemplified by Fast-WAM~\cite{yuan2026fastwam}, learn observation features with future video supervision and predict actions without generating futures at inference.
These interfaces differ in where predictive information enters action computation and in the computation devoted to future generation.

By encoding the current observation once and caching its features for action denoising, Fast-WAM avoids iterative video generation and reduces inference cost relative to the future-generating variants~\cite{yuan2026fastwam}.
To examine robustness beyond standard tasks, we compare Fast-WAM with its future-conditioned FastWAM-IDM and joint-prediction FastWAM-Joint variants on LIBERO-Plus, which perturbs observations, instructions, and scene configurations~\cite{fei2025liberoplus}.
This comparison reveals a substantial generalization gap: the Context model achieves 50.25\% success, compared with 71.10\% for FastWAM-IDM and 71.57\% for FastWAM-Joint (\cref{tab:libero-plus-perturbations}).
These results motivate our focus on improving context-based Fast-WAM: \emph{can we narrow this gap without increasing model size or inference cost?}

To investigate a possible source of this gap, we formulate Context learning as a shared representation bottleneck in a controlled linear--quadratic--Gaussian (LQG) system.
An encoder compresses observation history into a finite-dimensional representation used to predict both actions and future targets.
Both prediction objectives update the same encoder: fitting predictable nuisance variation can consume capacity that would otherwise support action-relevant information.
The abstraction follows Fast-WAM's Context information path: the future head provides supervision during training, while only the observation encoder and action head are used at evaluation.
Real videos entangle relevant and nuisance factors; LQG exposes latent states and a known control law to isolate their influence on action learning.

The LQG system provides independent relevant and nuisance states with matched dynamics and scale.
A coefficient $\alpha$ varies their mixture in the future target while preserving its marginal distribution, observations, action supervision, architecture, and overall future-loss weight.
As $\alpha$ increases over the evaluated grid, mean action error decreases; moving from nuisance-only to relevant-only future targets reduces conditional Gaussian KL by 43.19\% (\cref{fig:lqg-results}(a)).
These findings suggest that action-relevant future supervision improves action learning within a fixed representation budget.

Inspired by this finding, we introduce \methodfullname (\method), a region-aware fine-tuning method for Fast-WAM.
We first use task-guided detection and segmentation to identify robot and task-object regions as spatial proxies for action relevance~\cite{liu2023groundingdino,ravi2024sam2}.
We separately normalize video flow-matching velocity losses over these regions and the background, then adjust their relative weights with $\alpha_{\mathrm{reg}}$.
Separate normalization prevents region size alone from determining the allocation of supervision.
Masks affect only the training loss; RGB inputs, video targets, action supervision, model size, and inference computation are unchanged.

With $\alpha_{\mathrm{reg}}=0.75$, \method improves LIBERO-Plus success from 50.25\% to 58.67\%, a gain of 8.42 percentage points, while retaining Fast-WAM's inference efficiency.
The same weight gains 9.04 points on long-horizon LIBERO-10 and 4.40 points on our five-task RoboTwin panel.
These improvements narrow the generalization gap without adding deployment cost.

Our contributions are threefold:
\begin{itemize}
    \item We use a controlled LQG study to show that action-relevant future targets improve action prediction and feature-space alignment within a fixed bottleneck.
    \item We introduce \method, which reweights region-normalized video losses using task masks only during training, preserving Fast-WAM's model size and inference computation.
    \item We demonstrate generalization gains on LIBERO-Plus and five-task RoboTwin, and show that better control need not coincide with better future video fidelity.
\end{itemize}

%% file: sec/fig_lqg_overview.tex
\begin{figure*}[t]
    \centering
    \begin{tabular}{@{}c@{\hspace{0.025\textwidth}}c@{}}
        \includegraphics[height=0.315\textwidth]{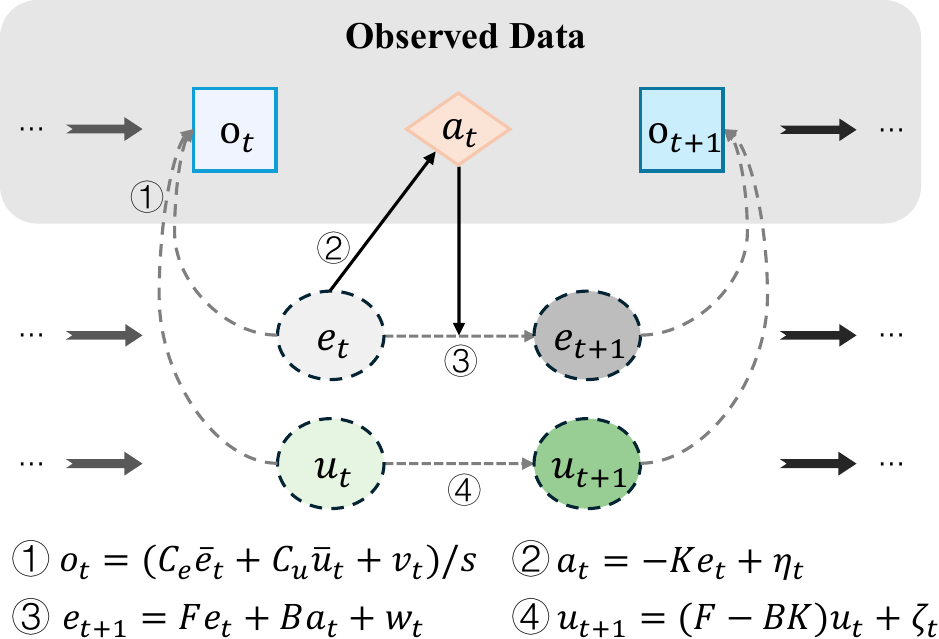} &
        \includegraphics[height=0.315\textwidth]{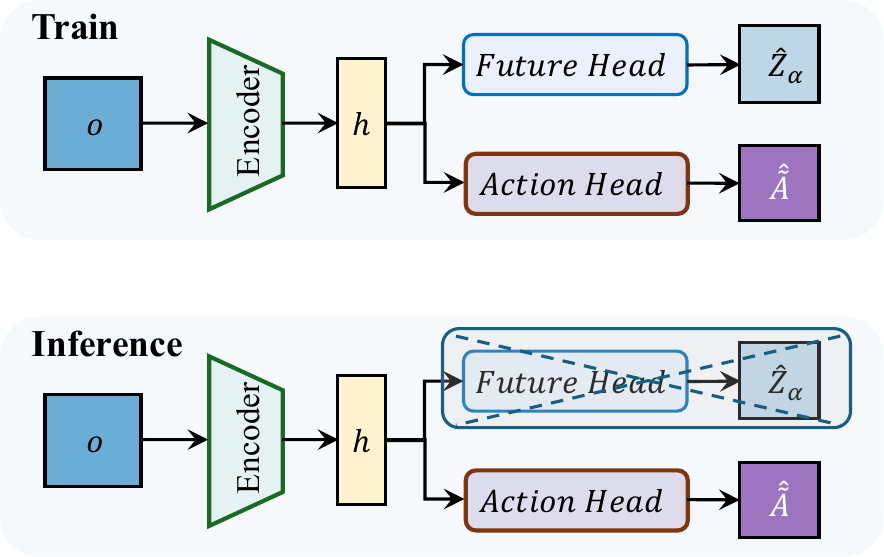} \\[2pt]
        \small (a) & \small (b)
    \end{tabular}
    \caption{\textbf{LQG environment and Neural context-based model.}
    \textbf{(a)} Observations $o_t$ mix action-relevant states $e_t$ and independent nuisance states $u_t$; the expert policy selects actions using only $e_t$. Shading marks observed variables; bars denote whitening.
    \textbf{(b)} A shared bottleneck $h$ supports action and future-target prediction during training. Inference uses only the encoder and action head.}
    \label{fig:lqg-overview}
\end{figure*}

%% file: sec/2_related.tex
\section{Related Work}
\label{sec:related}

\subsection{World Action Models for Efficient Control}
Video-based policies such as UniPi~\cite{du2023unipi} and Vidar~\cite{feng2025vidar} generate visual futures from which robot actions are inferred, using video prediction to specify intended scene evolution.
Iterative video denoising adds computation to action generation; DreamZero and LingBot-VA identify this inference burden as a bottleneck for reactive control~\cite{ye2026dreamzero,li2026lingbotva}.

Recent WAMs reduce the computation devoted to future generation.
LingBot-VA trains action prediction on noisy visual representations, allowing video denoising to stop early, and reuses cached history during autoregressive inference~\cite{li2026lingbotva}.
DreamZero-Flash decouples video and action noise schedules during training so that action prediction tolerates partially noisy video context, enabling single-step inference~\cite{ye2026dreamzero}.
These designs retain future visual tokens while reducing the work needed to use them for control.

Fast-WAM~\cite{yuan2026fastwam} removes future video generation at inference while retaining video co-training.
In its Context framework, a single video-backbone pass encodes the current observation, and the resulting features condition action denoising.
Future prediction therefore supports control through the representations learned during training.
Building on this framework, we study how the information emphasized by future supervision affects action learning and use regional loss weighting to improve control without adding inference computation.

\subsection{Task-Relevant Predictive Learning}
Suppressing nuisance information is a longstanding objective in visual control.
Task Informed Abstractions separate reward-correlated features from distractors~\cite{fu2021tia}, while Denoised MDPs factor representations by controllability and reward relevance~\cite{wang2022denoised}.
Segmentation Dreamer uses task-focused reconstruction and selective losses in visual reinforcement learning, retaining full-image inputs without deployment-time segmentation~\cite{kim2025sd}.
Our focus is supervised action learning in context-based WAMs: we study capacity competition and reweight region-normalized video velocity losses to improve Fast-WAM's generalization while preserving the prediction targets and inference computation.

MaskWAM~\cite{yu2026maskwam} adds future-mask prediction and optional first-frame mask prompts, expanding the visual channels for semantic grounding.
\method instead uses masks only in the training-loss reduction, without adding mask outputs or policy inputs.
Other WAM objectives also emphasize action relevance: VITA supervises predicted futures through a frozen inverse-dynamics model~\cite{zhao2026limits}, and $\Delta$WAM distills local action-sensitive changes from an action-conditioned world model~\cite{wu2026deltawam}.
Our contribution combines an intervention that preserves the synthetic target's marginal distribution with a simple spatial weighting of existing video supervision and diagnostics relating prediction quality to control.

%% file: sec/3_method.tex
\section{Methodology}
\label{sec:method}

Fast-WAM~\cite{yuan2026fastwam} jointly trains video and action diffusion transformers (DiTs).
During training, masked attention restricts the action DiT's visual context to current-observation tokens, which cannot attend to future-video tokens.
Future prediction therefore supervises the observation representation without supplying future inputs to the action branch.
At inference, Fast-WAM computes and caches observation features once for action denoising, forming a context-based WAM that requires no future-video generation.

\input{sec/3_1_lqg}

\input{sec/3_2_ras}

%% file: sec/3_1_lqg.tex
\subsection{Studying Context-Based WAMs in a Linear--Quadratic--Gaussian Setting}
\label{sec:lqg}

Future video prediction can require information irrelevant to the desired action~\cite{fu2021tia,wang2022denoised}, creating potential competition for the limited capacity of the observation representation used by the action branch.
To study this interaction under controlled conditions, we pair a linear--quadratic--Gaussian (LQG) simulator with a bottleneck neural model of Context learning.

LQG provides a tractable control setting~\cite{tian2023latent} for generating observation sequences, ground-truth expert actions, and future-state targets.
Observations combine action-relevant states $e_t$ with independent nuisance states $u_t$; the expert policy uses only $e_t$ (\cref{fig:lqg-overview}(a)).
Trained on these data, the neural model abstracts the shared representation supporting action and future-target prediction (\cref{fig:lqg-overview}(b)).
Simulator and network details appear in \cref{sec:lqg-simulator,sec:lqg-network}.

\paragraph{LQG data generation.}
At time $t$, the expert action $a_t$, latent states, and observation $o_t$ follow
\begin{equation}
    \begin{aligned}
        a_t&=-Ke_t+\eta_t,\\
        e_{t+1}&=Fe_t+Ba_t+w_t,\\
        u_{t+1}&=(F-BK)u_t+\zeta_t,\\
        o_t&=(C_e\bar e_t+C_u\bar u_t+v_t)/s.
    \end{aligned}
    \label{eq:lqg-dynamics}
\end{equation}
$F$ and $B$ are state-transition and action-input matrices, and $K$ is the expert's linear-quadratic regulator gain.
$\eta_t,w_t,\zeta_t,v_t$ are mutually independent zero-mean Gaussian noises for exploration, relevant-state dynamics, nuisance dynamics, and observations, respectively.
Substituting $a_t=-Ke_t+\eta_t$ into the $e_t$ dynamics yields $e_{t+1}=(F-BK)e_t+B\eta_t+w_t$.
To control dynamical complexity when varying $\alpha$, we let $u_t$ evolve with this same matrix $F-BK$ and match its noise covariance to that of $B\eta_t+w_t$.
The initial states are sampled independently from the common stationary Gaussian distribution to avoid initialization transients.
$C_e,C_u$ map whitened states (bars) into observations; fixed $s>0$ sets input magnitude without changing signal-to-noise ratio.

Predicting future observations directly would retain the relevant/nuisance composition specified by $C_e,C_u$ in \cref{eq:lqg-dynamics}.
To test which predictive information supports action learning, we instead vary a readout of the same simulated futures.
Let $E_f,U_f\in\mathbb R^m$ collect the whitened relevant and nuisance states, respectively, over the future horizon.
The future head's auxiliary training target is
\begin{equation}
    Z_\alpha=\sqrt{\alpha}\,E_f+\sqrt{1-\alpha}\,U_f,
    \qquad \alpha\in[0,1].
    \label{eq:lqg-mixture}
\end{equation}
Here $\alpha$ varies the target from nuisance-only ($0$) to relevant-only ($1$).
Because $E_f$ and $U_f$ are independent zero-mean Gaussian vectors with equal covariance, the square-root weights preserve $Z_\alpha$'s marginal distribution and scale.
Across $\alpha$, only these derived auxiliary labels change; input observation histories and expert actions remain fixed to compare their effects on the same action-prediction task.

\begin{figure*}[t]
    \centering
    \begin{tabular}{@{}c@{\hspace{0.02\textwidth}}c@{}}
        \includegraphics[width=0.485\textwidth]{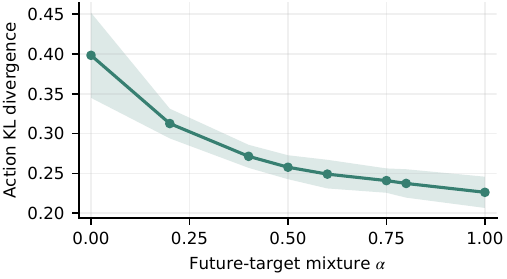} &
        \includegraphics[width=0.485\textwidth]{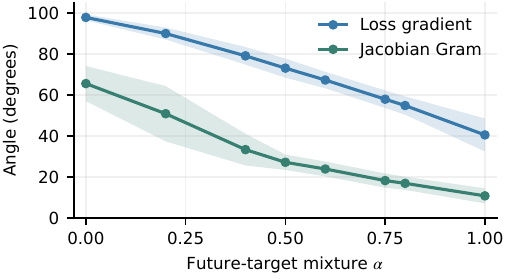} \\[2pt]
        \small (a) & \small (b)
    \end{tabular}
    \caption{\textbf{Future-target relevance improves prediction and alignment.}
    (a) Conditional Gaussian KL. (b) Mean per-trajectory signed loss-gradient and unsigned Jacobian Gram angles between action and future heads at $h$; lower values indicate closer alignment.
    Lines connect five-seed means; shading denotes pointwise 95\% Student-$t$ intervals.}
    \label{fig:lqg-results}
\end{figure*}

\paragraph{Neural context-based model.}
We abstract Fast-WAM's shared observation pathway with a neural encoder and separate action and future-target heads (\cref{fig:lqg-overview}(b)).
Let $X\in\mathbb R^p$ denote observation history and $\widetilde A\in\mathbb R^q$ a normalized action chunk.
The encoder maps $X$ to a bottleneck $h$ used by both heads:
\begin{equation}
    h=f_\theta(X)\in\mathbb R^d,\qquad
    \hat{\widetilde A}=g_\psi(h),\quad \hat Z_\alpha=d_\omega(h).
    \label{eq:shared-bottleneck}
\end{equation}
The action and future-target losses jointly update the encoder:
\begin{equation}
    \mathcal J_\alpha=\mathbb E\!\left[
    \frac{\|\widetilde A-\hat{\widetilde A}\|_2^2}{q}
    +\frac{\|Z_\alpha-\hat Z_\alpha\|_2^2}{m}\right].
    \label{eq:lqg-objective}
\end{equation}
The action objective remains unchanged as $\alpha$ varies; $\alpha=0$ retains nuisance-only future supervision.
Only the encoder and action head are used at inference.
The bottleneck fixes the representation budget for shared predictive learning.

\paragraph{Protocol and findings.}
We instantiate \cref{eq:shared-bottleneck} with multilayer perceptrons and a four-dimensional representation for eight-dimensional relevant and nuisance states.
We report results over multiple random seeds, evaluating on held-out trajectories from each corresponding world.
We evaluate action prediction using conditional Gaussian KL, which weights errors in the predicted mean by the known conditional precision.
Full settings and metric definitions are in \cref{sec:lqg-appendix}.

We plot mean KL versus $\alpha$ in \cref{fig:lqg-results}(a), showing decreasing KL as future targets become more action-relevant.
Increasing $\alpha$ from $0$ to $1$ reduces mean KL by 43.19\%; increasing it from $0.5$ to $1$ yields a 12.22\% reduction.
Both endpoint comparisons improve in all five seeds.
These results show that, under a fixed bottleneck capacity and unchanged action supervision, predicting more action-relevant future information benefits action learning.
The gains are consistent with competition for shared capacity: nuisance prediction can consume representational resources that would otherwise support action prediction.

We further examine the alignment of the action and future heads at $h$, using frozen checkpoints and the same held-out trajectories (\cref{fig:lqg-results}(b)).
From $\alpha=0$ to $1$, the mean per-trajectory loss-gradient angle falls from $97.94^\circ$ to $40.47^\circ$, and the Jacobian Gram angle from $65.60^\circ$ to $10.67^\circ$.
Both angles decrease at every evaluated step in each of the five seeds, supporting greater local compatibility of the two objectives and closer alignment of their sensitivity directions.
Definitions and sensitivity checks are provided in \cref{sec:lqg-alignment}.

The MLP abstraction captures shared representation learning while simplifying the architecture and training dynamics of DiT-based WAMs.
Within this scope, the findings motivate action-relevant future video supervision.

%% file: sec/3_2_ras.tex
\subsection{From LQG to Region-Aware Supervision}
\label{sec:ras-wam}

\Cref{sec:lqg} identifies supervision relevance as a controllable factor in action prediction: increasing $\alpha$ emphasizes action-relevant future states while keeping action supervision fixed.
However, real videos do not expose this latent decomposition.
Nevertheless, robot and task-object regions provide a spatial proxy, under the premise that they contain a higher proportion of action-relevant information than the remaining scene.
\method translates this premise into controllable regional weighting of future video supervision.

In order to extract task-semantic information about the robot, manipulated objects, and goal or reference objects, we use a pretrained segmentation model with task-guided detections to obtain their masks from RGB videos~\cite{liu2023groundingdino,ravi2024sam2}.
The union of these masks defines the action-relevant region; the remaining pixels form a nuisance-region proxy, with uncertain pixels excluded from both.
We downsample the two masks through spatial and temporal pooling to the latent grid of Wan's 3D autoencoder.
The resulting $\rho(p),\nu(p)\in[0,1]$ denote action-relevant and nuisance coverage, respectively, at supervised location $p$.

\paragraph{Region-normalized velocity supervision.}
Context-based Fast-WAM uses flow matching for action and video prediction.
Its original objective sums the two velocity losses:
\begin{equation}
    \begin{aligned}
        \mathcal L_{\mathrm{base}}&=\mathcal L_{\mathrm{act}}+\mathcal L_{\mathrm{vid}},\\
        \mathcal L_s&=\mathbb E\!\left[w_s(\tau_s)
        \operatorname{MSE}(v_\theta^s,v_\star^s)\right].
    \end{aligned}
    \label{eq:flow-velocity-losses}
\end{equation}
For branch $s\in\{\mathrm{act},\mathrm{vid}\}$, $v_\theta^s$ and $v_\star^s$ denote predicted and target velocities, and MSE averages over valid supervised coordinates.
Here $\tau_s$ is the branch-specific noise level; its sampling and timestep weight $w_s$ remain unchanged.
Let $\ell_p=w_{\mathrm{vid}}(\tau_{\mathrm{vid}})\operatorname{MSE}_c(v_{\theta,p}^{\mathrm{vid}},v_{\star,p}^{\mathrm{vid}})$ be the per-location video error, averaged over latent channels.

For each example, regional normalization gives
\begin{equation}
    \begin{aligned}
        \bar\rho(p)&=\frac{\rho(p)}{\sum_q\rho(q)}, &
        \bar\nu(p)&=\frac{\nu(p)}{\sum_q\nu(q)},\\
        \mathcal L_{\mathrm{rel}}&=\sum_p\bar\rho(p)\,\ell_p, &
        \mathcal L_{\mathrm{nui}}&=\sum_p\bar\nu(p)\,\ell_p.
    \end{aligned}
    \label{eq:regional-loss}
\end{equation}
This normalization prevents region size from determining its contribution to the loss.
We replace uniform video supervision with
\begin{equation}
    \mathcal L_{\mathrm{vid}}^{\mathrm{RAS}}=
    \mathbb E\!\left[\alpha_{\mathrm{reg}}\mathcal L_{\mathrm{rel}}
    +(1-\alpha_{\mathrm{reg}})\mathcal L_{\mathrm{nui}}\right],
    \label{eq:ras-video-loss}
\end{equation}
where $\alpha_{\mathrm{reg}}\in[0,1]$ controls the relative emphasis on the two regions.
The combined fine-tuning objective is
\begin{equation}
    \mathcal L_{\mathrm{RAS}}=
    \mathcal L_{\mathrm{act}}+\mathcal L_{\mathrm{vid}}^{\mathrm{RAS}}.
    \label{eq:ras-total-loss}
\end{equation}
The video loss reweights per-location prediction errors while retaining the original target velocities.
RGB inputs and action supervision remain unchanged.

Increasing $\alpha_{\mathrm{reg}}$ raises the coefficient of the task-region gradient and lowers that of the nuisance-region gradient, encouraging the shared predictive representation to retain action-relevant information.
This serves the same purpose as increasing $\alpha$ in LQG: reducing nuisance influence within future supervision.
Regional weighting translates this motivation into video supervision, using spatial masks as a practical proxy for action relevance.
Mask acquisition, alignment, and implementation are detailed in \cref{sec:ras-implementation}.

%% file: sec/4_experiments.tex
\input{sec/fig_efficiency}

\section{Experiments and Results}
\label{sec:experiments}

\subsection{Datasets and Evaluation Metrics}
\label{sec:datasets-metrics}
\paragraph{Benchmarks.}
LIBERO-Plus~\cite{fei2025liberoplus} tests generalization through seven perturbation categories across Spatial, Object, Goal, and Long (LIBERO-10).
We use the official Fast-WAM training recipe and compare uniform with regional video supervision under the same training conditions.
We report episode-pooled success rate (SR) and the macro average across perturbation categories.
We evaluate five RoboTwin tasks~\cite{chen2025robotwin}, each with 500 randomized training demonstrations and 100 randomized test episodes per model, using unseen instructions.
The reference is a task-trained Fast-WAM baseline, and mean SR averages the five tasks.

\paragraph{Inference cost.}
We report TFLOPs per action-chunk call, inference latency (mean$\pm$standard deviation), and calls per second.
Full protocols, native model configurations, and standard-LIBERO results appear in \cref{sec:experimental-setup,sec:libero-plus-reporting,sec:standard-reporting,sec:robotwin-appendix,sec:inference-efficiency}.
Unless specified, RAS-WAM uses $\alpha_{\mathrm{reg}}=0.75$; see \cref{sec:regional-ablation} for the ablation study of $\alpha_{\mathrm{reg}}$.

\subsection{Generalization Performance}
\label{sec:generalization-results}
\paragraph{LIBERO-Plus.}
\label{sec:libero-plus}
\Cref{fig:libero-plus-efficiency} summarizes the success--cost trade-off: RAS-WAM raises SR from 50.25\% to 58.67\% (+8.42 percentage points, pp) while retaining Fast-WAM's model size and 3.74 TFLOPs per call.
It narrows the gap to FastWAM-IDM (71.10\%) and FastWAM-Joint (71.57\%) without adding an inference stage.
MaskWAM achieves a higher SR (67.30\%), but its native configuration has $2.64\times$ RAS-WAM's measured latency (672.4 vs.\ 254.6\,ms).
\Cref{tab:libero-plus-perturbations} provides the detailed breakdown, showing gains in all seven perturbation categories.

\input{data/libero_plus_perturbations}

To evaluate whether region-aware supervision also benefits joint-prediction and future-conditioned WAMs, we apply RAS to FastWAM-Joint and FastWAM-IDM, respectively.
Following the controlled design of Fast-WAM~\cite{yuan2026fastwam}, we keep the backbone, initialization, data, and training recipe fixed, varying only the video--action architecture.
FastWAM-Joint jointly denoises future video and actions; FastWAM-IDM conditions action prediction on generated futures, whereas Fast-WAM uses current-observation features.
At $\alpha_{\mathrm{reg}}=0.75$, regional supervision gains +8.42\,pp for Fast-WAM, +2.11\,pp for FastWAM-IDM, and +0.12\,pp for FastWAM-Joint.
We hypothesize that access to predicted futures reduces reliance on a compressed observation representation, alleviating the bottleneck and leaving less scope for regional supervision to help.

\paragraph{RoboTwin.}
\label{sec:robotwin}
\input{data/robotwin_five_tasks}

In \cref{tab:robotwin-five-tasks}, we present RAS-WAM's results on five RoboTwin tasks.
RAS-WAM improves mean SR over Fast-WAM from 82.20\% to 86.60\% (+4.40\,pp).
The gains are largest for moving the stapler (+10\,pp) and hammering the block (+8\,pp), followed by opening the microwave (+4\,pp); SR is unchanged for clicking the bell and putting bottles in the dustbin.
These results extend the observed benefit to a second benchmark; the complete weight sweep is in \cref{tab:robotwin-five-tasks-full}.

%% file: sec/fig_efficiency.tex
\begin{figure}[t]
    \centering
    \includegraphics[width=\columnwidth]{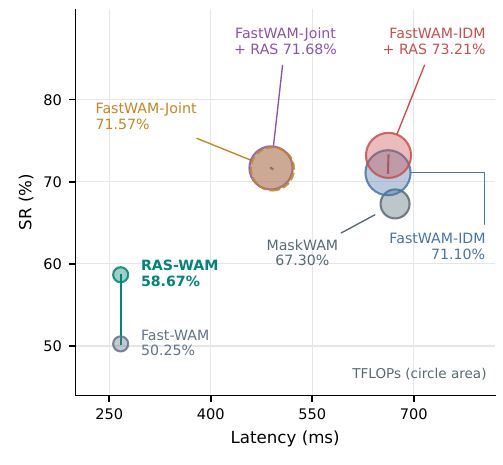}
    \caption{\textbf{Generalization versus inference cost.}
    RAS-WAM and +RAS use $\alpha_{\mathrm{reg}}=0.75$.
    Circle area denotes TFLOPs/call.
    Fast-WAM and RAS-WAM share the Fast-WAM latency reference.}
    \label{fig:libero-plus-efficiency}
\end{figure}

%% file: data/libero_plus_perturbations.tex
\providecommand{\maskwamtextcache}{text-cache miss}
\begin{table*}[t]
    \centering
    \caption{\textbf{LIBERO-Plus generalization and inference cost.}
    SR is in \%; Avg./Macro weight episodes/categories.
    RAS-WAM and +RAS use $\alpha_{\mathrm{reg}}=0.75$; bold/underline mark best/second-best values.
    $^{\dagger}$Results reproduced from LIBERO-Plus~\cite{fei2025liberoplus} (WorldVLA, $\pi_0$) and FlowMem~\cite{shi2026flowmem} (MemoryVLA).}
    \label{tab:libero-plus-perturbations}
    \footnotesize
    \setlength{\tabcolsep}{1.5pt}
    \renewcommand{\arraystretch}{1.15}
    \begin{tabular*}{\textwidth}{@{\extracolsep{\fill}}l*{12}{r}@{}}
        \toprule
        Model & Init. & Cam. & Lang. & Noise & Bg. & Lay. & Light & Avg. & Macro & TFLOPs$\downarrow$ & Lat. (ms)$\downarrow$ & Hz$\uparrow$ \\
        \midrule
WorldVLA$^{\dagger}$~\cite{cen2025worldvla} & 27.9 & 0.1 & 41.6 & 10.9 & 17.1 & 38.0 & 43.7 & 25.0 & -- & -- & -- & -- \\
$\pi_{0}$$^{\dagger}$~\cite{black2024pi0} & 6.0 & 13.8 & 58.8 & \textbf{79.0} & \underline{81.4} & 68.9 & 85.0 & 53.6 & -- & -- & -- & -- \\
MemoryVLA$^{\dagger}$~\cite{shi2026memoryvla} & 50.2 & 10.3 & 79.5 & 31.1 & \textbf{89.4} & 75.1 & 65.3 & 55.0 & -- & -- & -- & -- \\
\midrule
Fast-WAM & 45.03 & 15.38 & 68.77 & 37.81 & 49.81 & 61.90 & 83.54 & 50.25 & 51.75 & \textbf{3.74} & \underline{266.9}$\pm$7.7 & \underline{3.75} \\
MaskWAM~\cite{yu2026maskwam} & \textbf{75.94} & 45.53 & 82.69 & 55.84 & 54.46 & 69.64 & 90.37 & 67.30 & 67.78 & \underline{13.87} & 672.4$\pm$5.9 & 1.49 \\
\midrule
FastWAM-Joint & 71.61 & 41.40 & 94.53 & \underline{61.34} & 63.20 & 79.08 & \underline{95.01} & 71.57 & 72.31 & 30.67 & 491.2$\pm$2.5 & 2.04 \\
FastWAM-Joint + RAS & 73.16 & 41.40 & 92.78 & 59.40 & 65.33 & 79.61 & \textbf{96.32} & \underline{71.68} & \underline{72.57} & 30.67 & 489.1$\pm$1.9 & 2.04 \\
\midrule
FastWAM-IDM & 68.97 & \underline{45.65} & \underline{94.60} & 58.71 & 62.08 & \textbf{81.64} & 89.75 & 71.10 & 71.63 & 33.43 & 662.0$\pm$7.1 & 1.51 \\
FastWAM-IDM + RAS & \underline{73.48} & \textbf{47.28} & \textbf{95.38} & 61.15 & 67.57 & \underline{79.93} & 92.56 & \textbf{73.21} & \textbf{73.91} & 33.43 & 662.7$\pm$7.3 & 1.51 \\
\midrule
\method (ours) & 60.58 & 18.07 & 82.50 & 43.54 & 61.34 & 68.07 & 87.04 & 58.67 & 60.16 & \textbf{3.74} & \textbf{254.6}$\pm$6.0 & \textbf{3.93} \\
        \bottomrule
    \end{tabular*}
\end{table*}

%% file: data/robotwin_five_tasks.tex
\begin{table}[t]
\centering\small
\caption{\textbf{RoboTwin generalization.} SR (\%) with 500 randomized training demonstrations and 100 randomized test episodes per task/model; RAS-WAM uses $\alpha_{\mathrm{reg}}=0.75$.}
\label{tab:robotwin-five-tasks}
\setlength{\tabcolsep}{2.5pt}
\begin{tabular*}{\columnwidth}{@{\extracolsep{\fill}}lrr@{}}\toprule
Task & Fast-WAM & RAS-WAM (ours) \\ \midrule
Move stapler to pad & \underline{55} & \textbf{65} \\
Beat block with hammer & \underline{80} & \textbf{88} \\
Click bell & \textbf{95} & \textbf{95} \\
Open microwave & \underline{92} & \textbf{96} \\
Put bottles in dustbin & \textbf{89} & \textbf{89} \\
\midrule
Mean & \underline{82.20} & \textbf{86.60} \\
\bottomrule\end{tabular*}
\end{table}

%% file: sec/5_analysis.tex
\subsection{Ablation Study}
\label{sec:analysis}

\paragraph{Influence of $\alpha_{\mathrm{reg}}$.}
\label{sec:regional-ablation}
\input{data/regional_ablation}

In \cref{tab:regional-ablation}, $\alpha_{\mathrm{reg}}=0$ applies video supervision only to background regions treated as nuisance, while $\alpha_{\mathrm{reg}}=1$ restricts it to estimated action-relevant regions.
Task-region weighting generally improves control over background-only supervision, broadly matching the LQG study.
$\alpha_{\mathrm{reg}}=1$ achieves the highest pooled LIBERO-Plus SR (59.34\%) among regional settings.
However, $0.75$ performs better on the harder Goal and long-horizon Long suites, by 1.62 and 2.74\,pp, respectively.
The average advantage of $1$ comes from the easier Spatial and Object suites (+3.41/+3.81\,pp relative to $0.75$).
We therefore select $0.75$ for its stronger Goal/Long performance and highest RoboTwin mean.

\begin{figure}[t]
    \centering
    \includegraphics[width=\columnwidth]{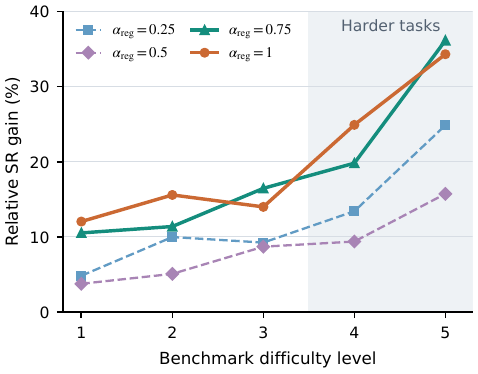}
    \caption{\textbf{Influence of $\alpha_{\mathrm{reg}}$ on tasks of varying difficulty.}
    Relative SR gains over Fast-WAM for nonzero regional weights; shading marks the harder Levels 4--5.}
    \label{fig:libero-plus-difficulty}
\end{figure}

\Cref{fig:libero-plus-difficulty} shows that the higher weights ($0.75$ and $1$) provide the largest relative gains at every difficulty level.
Their gains reach 36.15\% and 34.32\% at Level 5, compared with 10.52\% and 12.03\% at Level 1, respectively, suggesting that stronger task-region supervision particularly benefits difficult tasks.
Episode counts and aggregation details are given in \cref{sec:libero-plus-reporting}.

\input{sec/5_1_video}

\input{sec/fig_attention_main}
\input{sec/fig_attention_enrichment}

\paragraph{Why $\alpha_{\mathrm{reg}}=1$ is not always optimal for RAS-WAM.}
Unlike LQG's independent factors with matched Gaussian dynamics, real videos entangle objects and scene context.
Automatic masks approximate relevance, and latent receptive fields cross their boundaries.
Video pretraining also encodes scene-wide appearance and motion priors.
Retaining background supervision ($\alpha_{\mathrm{reg}}<1$) may therefore preserve context and regularize representations, benefiting goal relations and multistep control.
Therefore, region-aware supervision in WAMs is only a spatial approximation to the action-relevance intervention in the LQG auxiliary target (\cref{eq:lqg-mixture}).
Furthermore, nonlinear DiTs predict velocity fields across noise levels, whereas the toy MLP predicts fixed Gaussian future targets.
Regional weighting changes noise-dependent optimization without exactly reproducing the LQG intervention.

\input{sec/5_2_attention}

%% file: data/regional_ablation.tex
\begin{table*}[t]
\centering
\caption{\textbf{Ablation study of $\alpha_{\mathrm{reg}}$ in RAS-WAM.}
For SSIM/LPIPS, Whole and Task denote full-frame and masked task-region scores, respectively.
Bold/underline mark best/second-best values.}
\label{tab:regional-ablation}
\label{tab:video-quality}
\footnotesize
\setlength{\tabcolsep}{1.5pt}
\renewcommand{\arraystretch}{1.15}
\begin{tabular*}{\textwidth}{@{\extracolsep{\fill}}l*{12}{r}@{}}\toprule
 & & \multicolumn{5}{c}{LIBERO-Plus SR $\uparrow$} & RoboTwin & \multicolumn{2}{c}{SSIM $\uparrow$} & \multicolumn{2}{c}{LPIPS $\downarrow$} & FVD $\downarrow$ \\
\cmidrule(lr){3-7}\cmidrule(lr){9-10}\cmidrule(lr){11-12}
Model & $\alpha_{\mathrm{reg}}$ & Spatial & Object & Goal & Long & Avg. & SR $\uparrow$ & Whole & Task & Whole & Task & Mean \\ \midrule
Fast-WAM & -- & 56.12 & 69.22 & 36.32 & 40.03 & 50.25 & 82.20 & 0.875 & 0.736 & \underline{0.0493} & 0.0695 & \underline{31.23} \\
\midrule
 & 0 & 61.37 & 69.94 & 40.41 & 32.95 & 50.97 & 78.60 & 0.863 & 0.680 & 0.0551 & 0.0881 & 34.52 \\
 & 0.25 & 60.66 & \underline{73.23} & 43.03 & \underline{46.45} & 55.69 & 84.20 & \textbf{0.880} & 0.753 & \textbf{0.0470} & \underline{0.0650} & \textbf{29.77} \\
\method & 0.5 & 62.28 & 70.49 & 38.40 & 45.73 & 54.02 & \underline{85.80} & \underline{0.877} & \textbf{0.761} & 0.0496 & \textbf{0.0639} & 31.64 \\
 & 0.75 & \underline{64.90} & 70.10 & \textbf{51.14} & \textbf{49.07} & \underline{58.67} & \textbf{86.60} & 0.871 & \underline{0.758} & 0.0547 & 0.0653 & 36.57 \\
 & 1 & \textbf{68.32} & \textbf{73.91} & \underline{49.52} & 46.33 & \textbf{59.34} & 82.20 & 0.847 & 0.754 & 0.0880 & 0.0686 & 244.05 \\
\bottomrule\end{tabular*}
\end{table*}

%% file: sec/5_1_video.tex
\input{sec/fig_video_main}

\paragraph{Predicted future video fidelity and control.}
\label{sec:video-quality}

Beyond task success, we examine how $\alpha_{\mathrm{reg}}$ affects the video DiT's future predictions.
These predictions are an offline diagnostic, since Fast-WAM and RAS-WAM infer actions without generating future video.
We evaluate the video DiT on 400 paired training-demonstration clips with shared observations, prompts, and sampling seeds (\cref{tab:video-quality}).
SSIM and LPIPS score eight future frames.
Task-region SSIM averages scores for windows centered within the task mask; task-region LPIPS averages the full-image spatial distance map within that mask.
FVD averages camera-wise distances over all nine stored frames, including the conditioned first frame (\cref{sec:video-metrics}).

At $0.75$, whole-frame LPIPS worsens from 0.0493 to 0.0547 and SSIM falls from 0.875 to 0.871 while reported control SR improves; task-region LPIPS decreases from 0.0695 to 0.0653.
FVD also increases from 31.23 to 36.57.
Task-region fidelity also does not consistently track control: $0.5$ has the lowest task-region LPIPS, whereas $1$ has the highest LIBERO-Plus SR.
These are model-setting comparisons across separate evaluations; control summaries lack checkpoint digests.

\Cref{fig:video-main} shows the cabinet-drawer example: $\alpha_{\mathrm{reg}}\leq0.75$ yields visually coherent frames without conspicuous background artifacts, whereas $1$ introduces blurred patches and dark spots in the lower main-view background.
This visual degradation coincides with a sharp FVD increase to 244.05 at $1$, compared with 29.77--36.57 across all lower weights (\cref{tab:video-quality}).
This is consistent with removing direct background supervision, but a selected clip cannot establish artifact prevalence or causality.
Full metrics appear in \cref{sec:video-diagnostics}; selection details and larger views are provided in \cref{sec:video-qualitative,fig:video-example-2}.

\emph{In summary, across these model settings, better control performance does not necessarily correspond to better future video prediction quality.}

%% file: sec/fig_video_main.tex
\begin{figure*}[t]
    \centering
    \includegraphics[width=\textwidth]{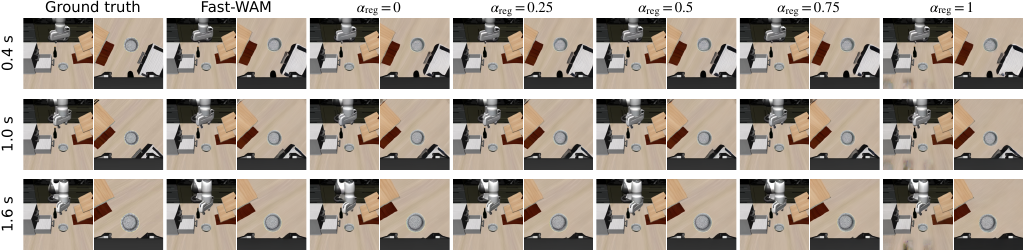}
    \caption{\textbf{Future frames generated by the video DiT.}
    All six Context settings at matched times; tiles show main/wrist views (left/right).
    Unlike weights $\leq0.75$, $\alpha_{\mathrm{reg}}=1$ shows blurred patches and dark spots in the lower main-view background.}
    \label{fig:video-main}
\end{figure*}

%% file: sec/fig_attention_main.tex
\begin{figure*}[t]
    \centering
    \includegraphics[width=0.90\textwidth]{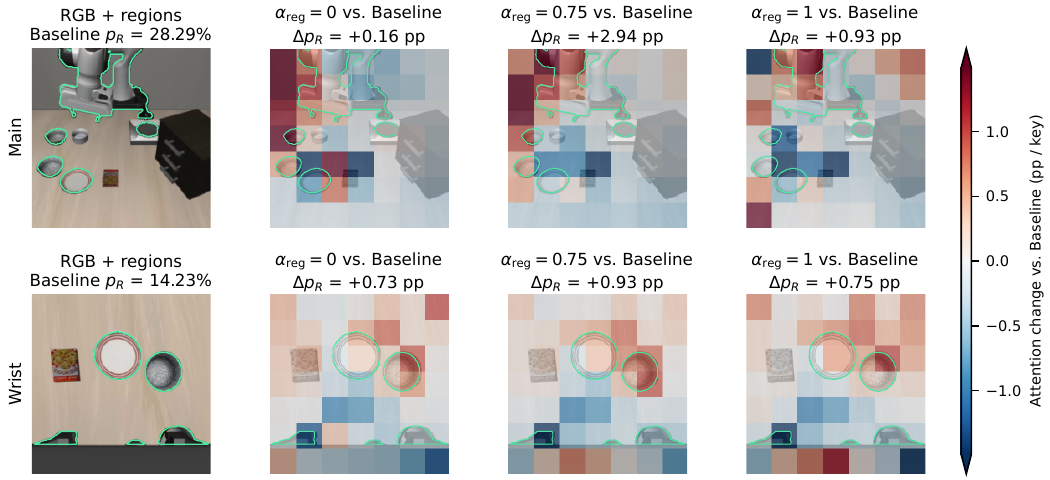}
    \caption{\textbf{Attention changes relative to the Fast-WAM baseline.}
    An annotation-screened high-gain example with task regions outlined in green.
    $\Delta p_R$ is the per-camera task-share change (pp).
    Maps normalize within each camera and share a symmetric difference scale clipped at the pooled 95th absolute percentile (arrows).}
    \label{fig:attention-main}
\end{figure*}

%% file: sec/fig_attention_enrichment.tex
\begin{figure}[t]
    \centering
    \includegraphics[width=\columnwidth]{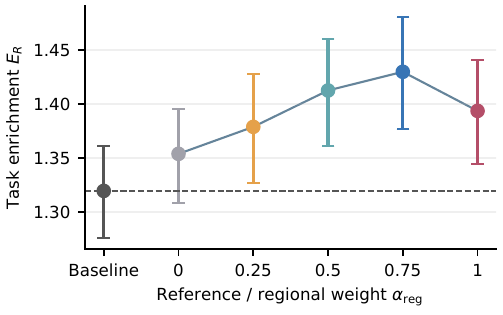}
    \caption{\textbf{Task-region attention enrichment.}
    Mean $E_R=P_R/f_R$ over 400 clips, where $P_R$ is task attention share and $f_R$ is the task fraction of valid image area.
    Bars show 95\% task-cluster intervals; the dashed line is the Fast-WAM baseline.}
    \label{fig:attention-enrichment}
\end{figure}

%% file: sec/5_2_attention.tex
\paragraph{Action-to-visual attention.}
\label{sec:attention}

\Cref{fig:attention-main} shows signed attention changes for an illustrative clip, with $\Delta p_R$ denoting the per-camera task-share change relative to Fast-WAM (\cref{sec:attention-examples}).
On the same 400 clips, we aggregate action-to-observation attention over all queries, heads, layers, and denoising steps.
At $0.75$, pooled task-region share $P_R$ increases from 20.91\% to 22.23\%: +1.32\,pp with a 95\% task-cluster interval of $[1.06,1.56]$ and 345/400 positive clips.
Area-normalized task enrichment $E_R=P_R/f_R$ divides the task attention share by the task-region fraction $f_R$ of valid image area; we average these ratios across clips.
$E_R=1$ denotes attention proportional to area, while $E_R>1$ indicates preferential attention to task regions.
Mean enrichment rises from 1.320 for Fast-WAM to 1.430 at $\alpha_{\mathrm{reg}}=0.75$, exceeding 1.394 at $1$ and indicating stronger area-normalized attention to task regions at $0.75$ (\cref{fig:attention-enrichment}).
Both within-camera selectivity and camera allocation contribute positively at $0.75$, whereas the within-camera contribution is negative at $1$ (\cref{tab:attention-camera}).
Fixed-input diagnostics preserve this pattern (\cref{sec:attention-appendix}).

%% file: sec/6_conclusion.tex
\section{Conclusion}
\label{sec:conclusion}
In conclusion, we introduce RAS-WAM to improve Fast-WAM's generalization through region-aware future video supervision.
Our controlled LQG study shows that emphasizing action-relevant future targets improves action prediction within a fixed representation bottleneck, motivating region-normalized video supervision.
At $\alpha_{\mathrm{reg}}=0.75$, RAS-WAM gains 8.42\,pp on LIBERO-Plus and 4.40\,pp on five-task RoboTwin without increasing model size or inference computation.
Across the evaluated settings, better control does not necessarily correspond to better future video fidelity.

Our masks approximate action relevance, and the LQG abstraction does not fully capture diffusion training.
WAM evaluations remain limited to simulation.
Future work could learn action-sensitive supervision that preserves useful scene context, adapt regional weighting across tasks and diffusion noise levels, and validate robustness on physical robots.

%% file: sec/llm_usage.tex
\section*{LLM Usage Statement}
We used ChatGPT to help write and revise portions of the code, prepare scripts for running experiments, and create figures from experimental results. We also used ChatGPT to prepare the manuscript draft under active human supervision and to edit selected passages for clarity and grammar. The authors take full responsibility for the code, experiments, figures, and scientific claims presented in the manuscript.

%% file: sec/X_suppl.tex
\clearpage
\appendix
\setcounter{page}{1}
\renewcommand{\thepage}{S\arabic{page}}
\setcounter{equation}{0}
\renewcommand{\theequation}{\thesection.\arabic{equation}}
\renewcommand{\theHequation}{appendix.\thesection.\arabic{equation}}
\setcounter{table}{0}
\renewcommand{\thetable}{\thesection.\arabic{table}}
\renewcommand{\theHtable}{appendix.\thesection.\arabic{table}}
\setcounter{figure}{0}
\renewcommand{\thefigure}{\thesection.\arabic{figure}}
\renewcommand{\theHfigure}{appendix.\thesection.\arabic{figure}}
\renewcommand{\topfraction}{0.95}
\renewcommand{\bottomfraction}{0.85}
\renewcommand{\textfraction}{0.05}
\renewcommand{\floatpagefraction}{0.75}
\renewcommand{\dbltopfraction}{0.95}
\renewcommand{\dblfloatpagefraction}{0.75}
\setcounter{topnumber}{5}
\setcounter{bottomnumber}{3}
\setcounter{totalnumber}{8}
\setcounter{dbltopnumber}{5}
\setlength{\floatsep}{8pt plus 2pt minus 2pt}
\setlength{\dblfloatsep}{8pt plus 2pt minus 2pt}
\setlength{\textfloatsep}{10pt plus 2pt minus 2pt}
\setlength{\dbltextfloatsep}{10pt plus 2pt minus 2pt}
\makeatletter
\setlength{\@fptop}{0pt}
\setlength{\@fpsep}{10pt plus 2pt minus 2pt}
\setlength{\@fpbot}{0pt plus 1fil}
\setlength{\@dblfptop}{0pt}
\setlength{\@dblfpsep}{10pt plus 2pt minus 2pt}
\setlength{\@dblfpbot}{0pt plus 1fil}
\makeatother
\maketitlesupplementary

\input{sec/appendix_lqg}
\setcounter{equation}{0}
\setcounter{table}{0}
\setcounter{figure}{0}
\input{sec/appendix_ras}
\setcounter{equation}{0}
\setcounter{table}{0}
\setcounter{figure}{0}
\input{sec/appendix_benchmarks}
\setcounter{equation}{0}
\setcounter{table}{0}
\setcounter{figure}{0}
\input{sec/appendix_video}
\setcounter{equation}{0}
\setcounter{table}{0}
\setcounter{figure}{0}
\input{sec/appendix_video_examples}

\setcounter{equation}{0}
\setcounter{table}{0}
\setcounter{figure}{0}
\input{sec/appendix_attention}

%% file: sec/appendix_lqg.tex
\section{Details of the Controlled LQG Study}
\label{sec:lqg-appendix}

\subsection{Context-Based Predictive Learning}
\label{sec:linear-details}
The controlled study isolates the action relevance of an auxiliary future target within a context-based architecture.
Observation history is encoded into a shared bottleneck; separate heads predict actions and future targets during training.
At inference, the action head receives the observation representation, and the future head is omitted.
The Context factorization in \cref{eq:shared-bottleneck} describes this shared information path.
The neural experiment below retains a bottleneck of fixed width and varies only the mixture coefficient.

\begin{table*}[t]
    \centering\small
    \caption{\textbf{Complete LQG results.} Context-model five-seed means and pointwise 95\% Student-$t$ intervals at every evaluated mixture coefficient. MSE uses physical action units; KL uses the known conditional covariance. Throughout performance tables, bold/underline mark best/second-best distinct reported values; ties share emphasis.}
    \label{tab:lqg-full}
    \input{data/lqg_context_full_results}
\end{table*}

\subsection{Simulator and Target Construction}
\label{sec:lqg-simulator}
The relevant state $e_t\in\mathbb R^8$ contains four position and four velocity coordinates; $u_t\in\mathbb R^8$ is independent of the relevant process.
The physical system is a damped double integrator:
\begin{equation}
    F=\begin{bmatrix}I_4&\Delta t I_4\\0&\rho I_4\end{bmatrix},\qquad
    B=\begin{bmatrix}\tfrac12\Delta t^2 I_4\\\Delta t I_4\end{bmatrix}.
\end{equation}
Each world seed selects $\Delta t\in\{0.08,0.10,0.12\}$ and $\rho\in\{0.90,0.95,0.98\}$.
The gain $K$ is obtained from the discrete algebraic Riccati equation with quadratic costs $Q=\operatorname{diag}(I_4,0.1I_4)$ and $R=0.05I_4$.
The expert policy uses state feedback as in \cref{eq:lqg-dynamics}; the learned policy must infer actions from noisy observations rather than receiving the latent state.

Exploration, process, and observation noise are $\eta_t\sim\mathcal N(0,0.1^2I_4)$, $w_t\sim\mathcal N(0,0.03^2I_8)$, and $v_t\sim\mathcal N(0,0.2^2I_{128})$.
Let $F_c=F-BK$ and $\Omega=0.03^2I_8+0.1^2BB^\top$.
Nuisance innovations satisfy $\zeta_t\sim\mathcal N(0,\Omega)$ independently of all other noise, matching the effective relevant-state innovation $B\eta_t+w_t$.
Both states are initialized independently with stationary covariance $\Sigma$, where
\begin{equation}
    \begin{aligned}
        \Sigma&=F_c\Sigma F_c^\top+\Omega,\\
        \bar e_t&=\Sigma^{-1/2}e_t,\quad \bar u_t=\Sigma^{-1/2}u_t.
    \end{aligned}
\end{equation}
The columns of $[C_e\ C_u]\in\mathbb R^{128\times16}$ are orthonormal, and the observation scale is $s=0.4$.
This common rescaling gives an average per-coordinate observation variance of $(16/128+0.2^2)/0.4^2=1.03125$, keeping typical network inputs near unit scale.
It scales signal and observation noise equally and remains fixed across all $\alpha$ settings.
Using time zero as the last observation, each trajectory supplies
\begin{equation}
    \begin{aligned}
        X&=[o_{-3};o_{-2};o_{-1};o_0]\in\mathbb R^{512},\\
        A&=[a_0;a_1;a_2;a_3]\in\mathbb R^{16},\\
        E_f&=[\bar e_1;\bar e_2;\bar e_3;\bar e_4]\in\mathbb R^{32},\\
        U_f&=[\bar u_1;\bar u_2;\bar u_3;\bar u_4]\in\mathbb R^{32}.
    \end{aligned}
\end{equation}
The selected experiment deliberately changes the auxiliary prediction task: rather than predicting future observations, the network predicts the mixed latent readout in \cref{eq:lqg-mixture}.
Each $Z_\alpha$ is computed from the same simulated future trajectory, with no additional target noise; observation histories $X$ and expert action targets $A$ remain identical across settings.
Simulator latents construct these auxiliary labels and are not supplied as network inputs.
Writing $\Sigma_f=\operatorname{Cov}(E_f)=\operatorname{Cov}(U_f)$, independence gives
\begin{equation}
    \operatorname{Cov}(Z_\alpha)
    =\alpha\Sigma_f+(1-\alpha)\Sigma_f=\Sigma_f.
\end{equation}
Together with zero means and Gaussianity, this establishes an unchanged marginal target distribution.
The intervention changes the mixture's relationship to actions; it does not change the simulator or its observation process.
The reported sweep tests auxiliary-target content and does not include a direct future-observation prediction baseline.
The mixed-target prediction loss is not equivalent to separately weighting two component reconstruction losses.

\subsection{Neural Architectures and Training}
\label{sec:lqg-network}
The Context encoder is a multilayer perceptron $512\!\to\!256\!\to\!256\!\to\!4$, with ReLU after the first two affine layers and a linear bottleneck output $h$.
The action head is an affine map $4\!\to\!16$ on $h$.
The auxiliary future branch applies a $4\!\to\!4$ affine map and ReLU, followed by a $4\!\to\!32$ affine decoder.
Only the encoder and action head are used for action prediction at evaluation.

For each seed, the encoder and future branch are first pretrained for 2,000 updates on 2,048 trajectories without action labels, using $\alpha_{\mathrm{pre}}=0.5$.
Every $\alpha$ setting starts from these same pretrained modules, with newly initialized action heads, then fine-tunes all parameters for 2,000 updates on 512 disjoint labeled trajectories.
The action targets are standardized coordinatewise using the labeled training set, with standard deviations floored at $10^{-3}$.
Fine-tuning minimizes the empirical version of \cref{eq:lqg-objective} with $q=16$ and $m=32$.
We use AdamW with learning rate $10^{-3}$, weight decay $10^{-4}$, gradient-norm clipping at 1, and batch sizes 128 and 64 for pretraining and fine-tuning, respectively.
Evaluation uses the final checkpoint; validation logging does not select the checkpoint.

Seeds 0--4 jointly vary the world, dataset, and initialization.
Within each seed, configurations share data, pretrained modules, and initializations of matching modules.
The grid is $\alpha\in\{0,0.2,0.4,0.5,0.6,0.75,0.8,1\}$, giving 40 Context fine-tuning runs.
Each is evaluated on 8,192 held-out trajectories from its corresponding world.
Simulator latents supply synthetic training targets and analytical evaluation quantities; only $X$ is available to the learned policy at inference.

\subsection{Metrics, Complete Results, and Scope}
\label{sec:lqg-metrics}
Let $\hat A(X)$ denote predictions converted back to physical action units.
We report action MSE per coordinate,
\begin{equation}
    \widehat{\mathrm{MSE}}=\frac{1}{qN}\sum_{i=1}^{N}\|A_i-\hat A(X_i)\|_2^2.
\end{equation}
The linear Gaussian simulator also provides the exact conditional distribution $A\mid X\sim\mathcal N(\mu_*(X),C)$.
For centered variables, with $\Sigma_{AB}$ denoting cross-covariance,
\begin{equation}
    \begin{aligned}
        \mu_*(X)&=\Sigma_{AX}\Sigma_{XX}^{-1}X,\\
        C&=\Sigma_{AA}-\Sigma_{AX}\Sigma_{XX}^{-1}\Sigma_{XA}.
    \end{aligned}
\end{equation}
Setting $\delta_i=\hat A(X_i)-\mu_*(X_i)$, our second metric is
\begin{equation}
    \widehat{\mathrm{KL}}=\frac{1}{2qN}\sum_{i=1}^{N}\delta_i^\top C^{-1}\delta_i.
\end{equation}
This is the KL per action coordinate between the true conditional Gaussian and a Gaussian with the neural mean and the same covariance $C$.
The network does not predict covariance; this metric measures mean error weighted by conditional precision.

\Cref{tab:lqg-full} reports equally weighted means across the five seeds.
Pointwise 95\% intervals in \cref{fig:lqg-results} use $\bar m\pm t_{0.975,4}s_m/\sqrt{5}$, where $s_m$ is the sample standard deviation across seeds.
Endpoint comparisons use paired per-seed differences; reported percentage reductions are ratios of the corresponding five-seed means.
\Cref{tab:lqg-reductions} summarizes these changes.
All listed comparisons improve in all five seeds, and their paired 95\% intervals for absolute changes exclude zero.

\begin{table}[!htbp]
    \centering\small
    \caption{\textbf{Relative error reductions (\%).} Each endpoint comparison improves in all five seeds.}
    \label{tab:lqg-reductions}
    \begin{tabular}{lrrrr}
        \toprule
         & \multicolumn{2}{c}{$\alpha:0\!\to\!1$} & \multicolumn{2}{c}{$\alpha:0.5\!\to\!1$} \\
        \cmidrule(lr){2-3}\cmidrule(lr){4-5}
        Model & MSE & KL & MSE & KL \\
        \midrule
        Context & 12.06 & 43.19 & 2.00 & 12.22 \\
        \bottomrule
    \end{tabular}
\end{table}

\begin{table*}[t]
    \centering\small
    \caption{\textbf{LQG alignment at frozen Context checkpoints.} Angles are in degrees; entries are five-seed means and pointwise 95\% Student-$t$ intervals. Defined pairs exclude zero-gradient cases; counts pool the five sets of 8,192 trajectories, while means weight seeds equally.}
    \label{tab:lqg-alignment}
    \input{data/lqg_alignment_full_results}
\end{table*}

\subsection{Action and Future Alignment at the Shared Feature}
\label{sec:lqg-alignment}
We evaluate the 40 frozen Context checkpoints on the same 8,192 held-out trajectories per seed used for the action metrics.
Both heads are evaluated offline, with no parameter updates; ordinary Context inference omits the future head.
Replaying the original simulator and checkpoints reproduces the stored action MSE, KL and future MSE within a maximum absolute discrepancy of $3.0\times10^{-8}$.
The following diagnostics use the standardized action coordinates of the training objective.

\paragraph{Signed loss-gradient angle.}
For one trajectory, let
\begin{equation}
    \begin{aligned}
        \ell_A&=\|\hat{\widetilde A}-\widetilde A\|^2/q,\qquad
        \ell_Z=\|\hat Z_\alpha-Z_\alpha\|^2/m,\\
        g_A&=\nabla_h\ell_A,\qquad g_Z=\nabla_h\ell_Z,\\
        \theta_{\mathrm{loss}}&=\arccos\frac{g_A^\top g_Z}{\|g_A\|_2\|g_Z\|_2}.
    \end{aligned}
    \label{eq:lqg-loss-angle}
\end{equation}
Here $q=16$ and $m=32$; the overall future-loss coefficient remains one.
``Signed'' means that the dot-product sign is retained, rather than taking its absolute value: angles lie in $[0^\circ,180^\circ]$.
Below $90^\circ$, a sufficiently small descent step on either loss at $h$ also reduces the other to first order.
This describes local compatibility in feature space, not an angle between encoder-parameter gradients or optimizer updates.

\paragraph{Output-Jacobian alignment.}
The Jacobians $J_A=\partial\hat{\widetilde A}/\partial h\in\mathbb R^{16\times4}$ and $J_Z=\partial\hat Z_\alpha/\partial h\in\mathbb R^{32\times4}$ have different output dimensions.
We therefore compare their sensitivity Gram matrices in the common hidden space:
\begin{equation}
    \begin{aligned}
        G_A&=J_A^\top J_A,\qquad G_Z=J_Z^\top J_Z,\\
        \theta_{\mathrm{Jac}}&=\arccos\frac{\operatorname{tr}(G_AG_Z)}{\|G_A\|_F\|G_Z\|_F}.
    \end{aligned}
    \label{eq:lqg-jacobian-angle}
\end{equation}
This unsigned angle lies in $[0^\circ,90^\circ]$ and measures agreement in sensitivity directions without using residual labels.
It does not retain derivative signs and is distinct from loss-gradient agreement.
Ordinary row-space principal angles would be uninformative: every $J_A$ has rank four and spans the whole hidden space.
Both diagnostics differentiate through the complete future branch, including its affine core, ReLU and decoder.
Autograd derivatives are checked against closed-form loss gradients and Jacobians for every observed activation pattern.

\paragraph{Aggregation and undefined angles.}
We compute each angle per trajectory, average its defined values within a seed, and then report the equally weighted mean and $t_{0.975,4}s/\sqrt5$ interval across seeds (\cref{tab:lqg-alignment}).
Both mean angles strictly decrease over all eight coefficients in every seed.
For $\alpha:0\!\to\!1$, paired seed-level reductions are $57.47^\circ$ with 95\% interval $[48.82,66.12]$ for $\theta_{\mathrm{loss}}$, and $54.92^\circ$ with $[43.59,66.25]$ for $\theta_{\mathrm{Jac}}$.
An angle is undefined when either vector norm is at most $10^{-12}$; zero Gram matrices are likewise excluded.
In these measurements, all exclusions coincide with a fully inactive future-core ReLU, giving both a zero future Jacobian and a zero future-loss gradient.
The numbers excluded over five seeds are 3,762, 1,680, 505, 365, 244, 131, 117 and 59 in increasing $\alpha$ order.

\paragraph{Sensitivity and interpretation.}
Restricting each seed to trajectories with defined angles at \emph{every} coefficient leaves 7,255, 6,674, 7,407, 7,343 and 7,519 trajectories for seeds 0--4.
Both curves remain strictly decreasing in each seed on this common support; mean loss-gradient angles change from $98.00^\circ$ to $39.65^\circ$, and Jacobian angles from $65.44^\circ$ to $9.19^\circ$.
Euclidean angles depend on the coordinates of $h$.
Whitening $h$ by its empirical held-out covariance $C_h$ transforms column gradients to $C_h^{1/2}g$ and Jacobians to $JC_h^{1/2}$; both trends remain strictly decreasing in all seeds, with endpoints $96.41^\circ\!\to40.32^\circ$ and $73.11^\circ\!\to12.15^\circ$, respectively.
Using physical-action-unit MSE also preserves the loss-angle trend ($97.87^\circ\!\to40.36^\circ$).

%% file: data/lqg_context_full_results.tex
\begin{tabular}{rrrrr}\toprule
$\alpha$ & Mean action MSE & 95\% interval & Mean KL & 95\% interval \\ \midrule
0 & 0.049917 & [0.044473, 0.055361] & 0.398228 & [0.344814, 0.451642] \\
0.2 & 0.046644 & [0.043189, 0.050099] & 0.312562 & [0.293932, 0.331192] \\
0.4 & 0.045286 & [0.042336, 0.048235] & 0.271420 & [0.256969, 0.285870] \\
0.5 & 0.044794 & [0.041851, 0.047737] & 0.257751 & [0.242730, 0.272771] \\
0.6 & 0.044546 & [0.041685, 0.047407] & 0.249085 & [0.231108, 0.267061] \\
0.75 & 0.044403 & [0.041580, 0.047225] & 0.240958 & [0.225678, 0.256239] \\
0.8 & \underline{0.044236} & [0.041482, 0.046990] & \underline{0.237384} & [0.219551, 0.255217] \\
1 & \textbf{0.043898} & [0.041044, 0.046752] & \textbf{0.226248} & [0.206643, 0.245853] \\
\bottomrule\end{tabular}

%% file: data/lqg_alignment_full_results.tex
\begin{tabular}{rrrrrr}\toprule
$\alpha$ & Mean $\theta_{\mathrm{loss}}$ & 95\% interval & Mean $\theta_{\mathrm{Jac}}$ & 95\% interval & Defined pairs \\ \midrule
0 & 97.94 & [96.50, 99.38] & 65.60 & [57.03, 74.16] & 37,198/40,960 \\
0.2 & 90.08 & [87.16, 93.00] & 50.85 & [37.34, 64.35] & 39,280/40,960 \\
0.4 & 79.16 & [74.87, 83.44] & 33.29 & [25.54, 41.05] & 40,455/40,960 \\
0.5 & 73.15 & [68.48, 77.81] & 27.10 & [23.34, 30.87] & 40,595/40,960 \\
0.6 & 67.33 & [63.30, 71.37] & 23.82 & [20.20, 27.43] & 40,716/40,960 \\
0.75 & 57.94 & [53.66, 62.22] & 18.15 & [14.67, 21.63] & 40,829/40,960 \\
0.8 & \underline{54.85} & [50.40, 59.31] & \underline{16.81} & [13.59, 20.03] & 40,843/40,960 \\
1 & \textbf{40.47} & [32.41, 48.53] & \textbf{10.67} & [7.00, 14.34] & 40,901/40,960 \\
\bottomrule\end{tabular}

%% file: sec/appendix_ras.tex
\section{RAS-WAM Implementation Details}
\label{sec:ras-implementation}

\subsection{Flow-matching Targets}
Both video and action branches use the same linear data-to-noise path.
For branch $s\in\{\mathrm{vid},\mathrm{act}\}$, let $x^s$ be the clean video latents or normalized action chunk and $\epsilon^s$ be independent Gaussian noise.
At noise level $\tau_s$, the noised input and target velocity are
\begin{equation}
    x_{\tau_s}^s=(1-\tau_s)x^s+\tau_s\epsilon^s,
    \qquad v_\star^s=\epsilon^s-x^s.
\end{equation}
The branches retain their original noise-level sampling and training weights.
RAS-WAM modifies only the spatial and temporal reduction of the video velocity error; the action velocity objective is unchanged.

\subsection{Task-region Definition and Mask Acquisition}
\label{sec:task-region-masks}

\paragraph{Task-region definition.}
We define the task region to include the robot, particularly its arms and grippers, manipulated objects, and task-specified goal or reference objects.
The corresponding masks are merged into a single task-region mask.
This region serves as a spatial proxy for action relevance; visual content outside it may still provide useful contextual information.

\paragraph{LIBERO.}
We use predefined task-specific object prompts, together with robot and gripper prompts, to obtain bounding boxes with Grounding DINO~\cite{liu2023groundingdino}.
These boxes are then passed to SAM2~\cite{ravi2024sam2} to produce object masks, which are merged into the task-region mask (\cref{fig:libero-task-masks}).
Detection and segmentation are performed independently on each RGB frame.
Ambiguous predictions and uncertain boundaries are marked as ignore regions and excluded from regional supervision.

\paragraph{RoboTwin.}
We obtain masks from simulator-provided actor IDs.
Specifically, we replay the recorded demonstration trajectories and extract per-frame instance segmentation from SAPIEN.
We then select the robot and task-specific objects by their actor IDs and merge their masks according to the task-region definition above (\cref{fig:robotwin-task-masks}).
Before using these masks for training, we validate the alignment of the replay with the original RGB videos and action records.

\input{sec/fig_mask_examples}

\subsection{Mask Alignment and Regional Loss}
\label{sec:mask-alignment}
We map RGB masks to the VAE latent grid before computing the regional video loss.

\paragraph{Spatial alignment.}
Masks follow the RGB frame selection and camera layout.
We resize categorical labels by nearest-neighbor interpolation, convert them to binary task/background maps, and area-average each map onto the latent grid; ignored pixels contribute to neither region.
In LIBERO, each $512\times512$ mask becomes $224\times224$, then a $14\times14$ coverage map by averaging $16\times16$ image patches.
Concatenating the main and wrist maps horizontally gives the $14\times28$ grid matching the RGB latents.

\paragraph{Temporal alignment.}
Wan's VAE keeps the conditioning frame separately and groups every four subsequent sampled frames.
For nine frames, we average spatial coverage over frames 1--4 and 5--8 to obtain the two supervised future latent steps; frame 0 is excluded from the loss.
Coverage is approximate: VAE receptive fields can cross pooling boundaries.

\paragraph{Applying the regional loss.}
At each latent location, we average the video velocity MSE over channels.
For each example, we weight these errors by $\rho$ or $\nu$ and divide by the corresponding total coverage, then combine the regional means with $\alpha_{\mathrm{reg}}$ and $1-\alpha_{\mathrm{reg}}$.
The original timestep weighting and batch averaging complete \cref{eq:regional-loss,eq:ras-video-loss}.
Both regions require nonzero coverage, even at $\alpha_{\mathrm{reg}}=0$ or $1$.
Action supervision is unchanged.

\subsection{Data Preparation and Deployment Cost}
\label{sec:ras-cost}
Masks are acquired offline and spatial coverage maps are cached for training.
Regional supervision introduces no additional learned parameters or model branches.
Deployment uses Fast-WAM's observation processing, including the video DiT, and action denoising; it requires no masks, segmentation models, or future-video generation.
Model size and inference computation are unchanged (\cref{sec:inference-efficiency}).

%% file: sec/fig_mask_examples.tex
\begin{figure*}[tp]
    \centering
    \includegraphics[width=0.90\textwidth]{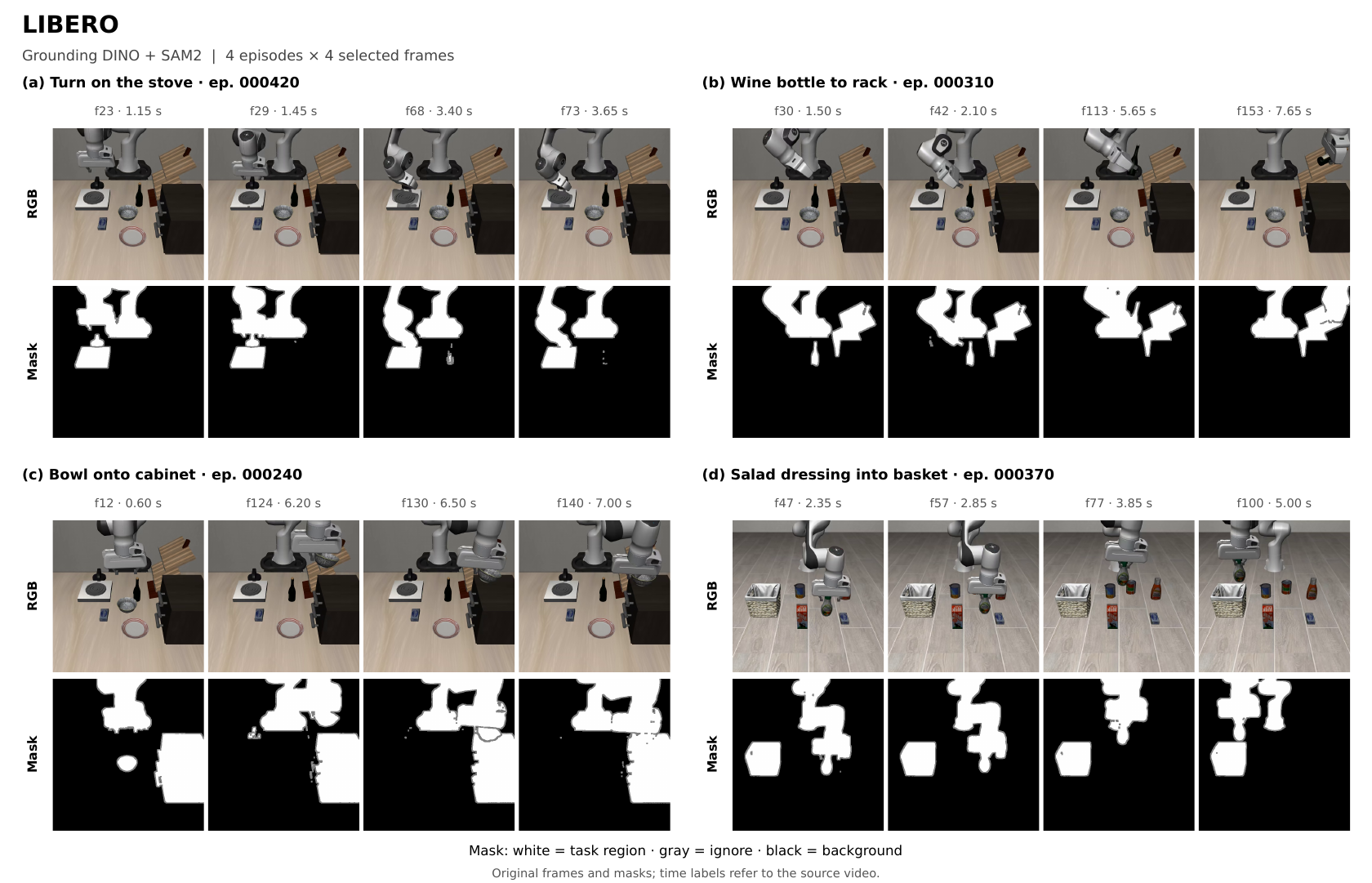}
    \caption{\textbf{Task-region masks in LIBERO.}
    Each group shows four selected frames from one episode, with RGB above the corresponding masks.
    White, gray, and black indicate task regions, ignored pixels, and background.}
    \label{fig:libero-task-masks}
\end{figure*}

\begin{figure*}[tp]
    \centering
    \includegraphics[width=0.90\textwidth]{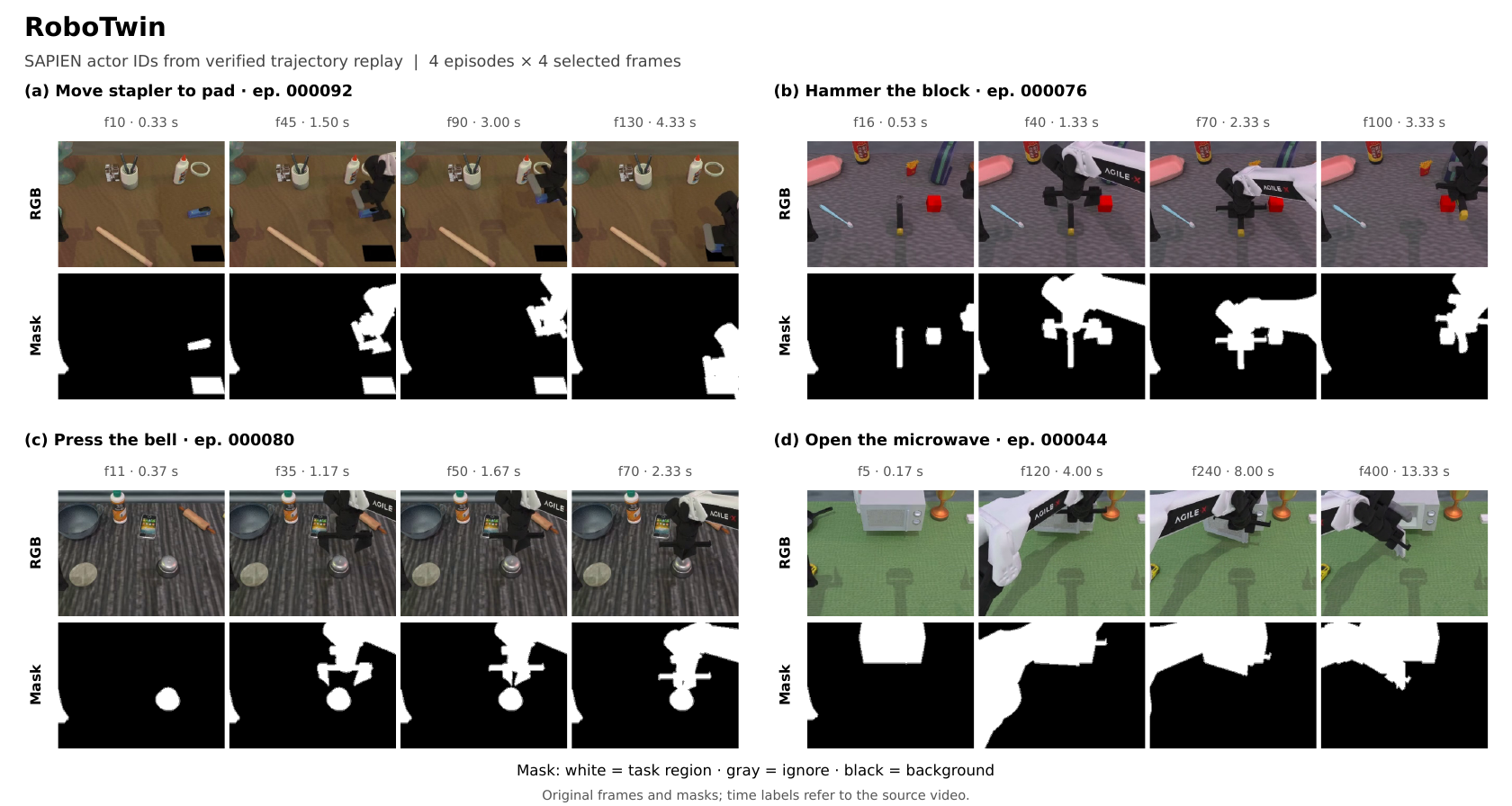}
    \caption{\textbf{Task-region masks in RoboTwin.}
    Four frames per episode show the original RGB and masks obtained from SAPIEN actor IDs.
    The layout and label colors follow \cref{fig:libero-task-masks}.
    Frames are selected for visual clarity and alignment.}
    \label{fig:robotwin-task-masks}
\end{figure*}

%% file: sec/appendix_benchmarks.tex
\section{Experimental Setup and Additional Results}
\label{sec:benchmark-appendix}

\subsection{Experimental Setup}
\label{sec:experimental-setup}
We use the official Fast-WAM training data for LIBERO-Spatial, Object, Goal, and Long (LIBERO-10)~\cite{yuan2026fastwam}.
The LIBERO baseline is the official uniform-loss Fast-WAM release.
Under the shared LIBERO protocol, the baseline and regional models use the same data, pretrained initialization, architecture, preprocessing, optimizer, and training budget (\cref{tab:libero-training-settings}).
We train on eight GPUs with a batch size of 16 per GPU, giving a global batch size of 128.
RAS-WAM changes only the video-loss reduction, retaining the action objective, velocity targets, noise sampling, and inference procedure.
For RoboTwin, we use 500 randomized training demonstrations per task.
The baseline and RAS-WAM use the same training framework and training settings to ensure a fair comparison.

\input{data/shared_training_settings}

The weight sweep uses $\alpha_{\mathrm{reg}}\in\{0,0.25,0.5,0.75,1\}$, with $0.75$ as the default.
The uniform-loss baseline is distinct from both background-only supervision at $0$ and equal regional weighting at $0.5$.
Control results describe fixed trained models for each setting.

\subsection{LIBERO-Plus}
\label{sec:libero-plus-reporting}
LIBERO-Plus~\cite{fei2025liberoplus} evaluates Spatial, Object, Goal, and Long under seven perturbation categories.
\Cref{tab:libero-plus-regional-full} complements the main perturbation breakdown with suite-level results for the regional-weight sweep, Joint/IDM variants, and MaskWAM.
Within the Fast-WAM weight sweep, $0.75$ gives the highest Goal and Long SR, while $1$ leads on Spatial and Object.
This suite-level pattern explains the stronger Goal/Long performance of the default weight despite the higher pooled SR at $1$.

\paragraph{Task-region versus background supervision.}
The $\alpha_{\mathrm{reg}}=0$ endpoint provides a background-only control: it retains action supervision and the same regional normalization, while assigning zero video-loss weight to the task region.
Switching to task-region-only video supervision at $1$ raises LIBERO-Plus Overall SR from 50.97\% to 59.34\% (+8.37\,pp); the default $0.75$ reaches 58.67\% (+7.71\,pp).
Every tested nonzero weight outperforms background-only supervision in Overall SR (\cref{tab:libero-plus-regional-full}).
The RoboTwin sweep shows the same task-average pattern, with $0.75$ improving SR from 78.60\% at $0$ to 86.60\% (\cref{tab:robotwin-five-tasks-full}).
With the training settings and action objective held fixed, these comparisons support the value of task-defined regions as a source of future-video supervision for control.

Overall SR pools successful and completed episodes; Macro averages the seven perturbation-category SRs equally.
For each difficulty level, SR uses that level's completed episodes, and relative gain is $100(S/S_{\mathrm{FW}}-1)\%$.
The 121 episodes without difficulty labels contribute to Overall and are omitted from difficulty-level aggregation.
\Cref{tab:libero-plus-difficulty-full} gives the full difficulty sweep: $0.75$ leads at Levels 3 and 5, and $1$ at Levels 1, 2, and 4.

\input{data/libero_plus_suite_summary}
\input{data/libero_plus_difficulty_full}

The WorldVLA and $\pi_0$ entries in the main comparison are taken from LIBERO-Plus~\cite{fei2025liberoplus}, and MemoryVLA from FlowMem~\cite{shi2026flowmem}, following their published evaluation protocols.

\input{data/libero_standard_latest}

\subsection{Standard LIBERO}
\label{sec:standard-reporting}
\label{sec:libero-standard}
We evaluate ten checkpoints on 40 LIBERO tasks~\cite{liu2023libero}: Fast-WAM, its five regional weights, and baseline/RAS pairs for FastWAM-Joint and FastWAM-IDM.
Every checkpoint uses the same 50 initial states per task (2,000 episodes, seed 42).
Evaluation uses ten denoising steps, action shift 1, replanning every ten actions, and thirty initial wait steps.
Episode limits are 400 steps for Spatial, Object, and Goal and 700 for Long; inference uses BF16 and compilation.

\Cref{tab:libero-standard} shows that default RAS-WAM improves all four suites, raising Overall from 96.20\% to 97.10\%.
The highest Overall in the context-based sweep is 97.35\% at $\alpha_{\mathrm{reg}}=1$.
For the other interfaces, RAS changes Joint from 98.20\% to 98.40\% and IDM from 98.55\% to 98.50\%.
Thus, the default model combines its LIBERO-Plus robustness gains with strong standard-task performance; the largest standard-task gain among the three interfaces occurs for Fast-WAM.

\subsection{RoboTwin}
\label{sec:robotwin-appendix}
Following the RoboTwin evaluation protocol, we run 100 episodes per task/model under \texttt{demo\_randomized}, with unseen instructions and seed parameter 0.
Mean SR averages the five equally sized task evaluations.

\Cref{tab:robotwin-five-tasks-full} shows that $0.75$ leads on moving the stapler, hammering the block, and opening the microwave, giving the highest task-average SR.
$0.5$ leads on clicking the bell and ties $1$ on putting bottles in the dustbin.
The default weight therefore gives the strongest average performance across this task panel.

\input{data/robotwin_five_tasks_full}

\subsection{Inference Efficiency}
\label{sec:inference-efficiency}
\paragraph{Measurement protocol.}
Inference latency is measured on an NVIDIA RTX 5880 Ada Generation 48\,GB GPU with PyTorch 2.7.1/CUDA 12.6, batch size one, BF16 weights, and compilation disabled.
Each model receives the same 20 observations, drawn from five tasks per LIBERO suite, after ten warm-up calls.
Each timed call is synchronized at both boundaries and spans prepared CPU image tensors through device transfer, text/observation encoding, and action prediction to denormalized CPU actions.
Checkpoint loading, disk decoding, and simulator rendering are outside this timing scope.

We report mean$\pm$sample SD latency and complete action-chunk calls per second, $1000/\overline{t}_{\mathrm{ms}}$.
FLOPs count dense matrix multiplication, convolution, and attention products, with two operations per multiply-add; latency additionally includes other operations and data movement.
\Cref{tab:inference-efficiency-full} gives each checkpoint's measurements.

\input{data/inference_efficiency_full}

Fast-WAM-family models use $224\times448$ two-camera inputs, 128 text tokens, and 32 seven-dimensional actions per call.
We evaluate MaskWAM using the official released checkpoint and configuration.
The comparison reports each model's native input/output workload.
MaskWAM uses the same timing hardware and PyTorch/CUDA versions.

\paragraph{Why RAS adds no inference computation.}
RAS-WAM changes the training loss while retaining Fast-WAM's current-observation encoding and ten action-denoising steps; both require 3.74 TFLOPs per call.
FastWAM-Joint instead uses ten joint video/action steps, while FastWAM-IDM uses ten future-video steps, video KV prefill, and ten action steps.
Timing includes these required latent computations but excludes decoding future RGB frames or masks for visualization.
\Cref{fig:libero-plus-efficiency} uses the release latency of 266.9\,ms as a shared graphical reference for Fast-WAM and RAS-WAM's identical inference graph; the independently measured $0.75$ latency of 254.6\,ms remains in \cref{tab:inference-efficiency-full}.

%% file: data/shared_training_settings.tex
\begin{table}[t]
\centering\small
\caption{\textbf{Training Config.}}
\label{tab:libero-training-settings}
\begin{tabular}{@{}ll@{}}
\toprule
Setting & Shared value \\
\midrule
GPUs & 8 \\
Batch size per GPU & 16 \\
Global batch size & 128 \\
Epochs & 10 \\
Optimizer & AdamW \\
Learning rate & $10^{-4}$ \\
Learning-rate schedule & Cosine \\
Weight decay & 0.01 \\
Seed & 42 \\
\bottomrule
\end{tabular}
\end{table}

%% file: data/libero_plus_suite_summary.tex
\begin{table*}[t]
\centering\small
\caption{\textbf{LIBERO-Plus success rates by suite.} SR (\%) for the Fast-WAM weight sweep, Joint/IDM variants, and MaskWAM. The default regional weight is $0.75$. Overall pools successful and completed episodes across the four suites.}
\label{tab:libero-plus-regional-full}
\begin{tabular*}{\textwidth}{@{\extracolsep{\fill}}llrrrrr@{}}
\toprule
Model & $\alpha_{\mathrm{reg}}$ & Spatial & Object & Goal & Long & Overall \\
\midrule
Fast-WAM & $-$ & 56.12 & 69.22 & 36.32 & 40.03 & 50.25 \\
RAS-WAM & $0$ & 61.37 & 69.94 & 40.41 & 32.95 & 50.97 \\
RAS-WAM & $0.25$ & 60.66 & 73.23 & 43.03 & 46.45 & 55.69 \\
RAS-WAM & $0.5$ & 62.28 & 70.49 & 38.40 & 45.73 & 54.02 \\
RAS-WAM & $0.75$ & 64.90 & 70.10 & 51.14 & 49.07 & 58.67 \\
RAS-WAM & $1$ & 68.32 & 73.91 & 49.52 & 46.33 & 59.34 \\
\midrule
FastWAM-Joint & $-$ & \underline{82.64} & 75.14 & 63.53 & 65.70 & 71.57 \\
FastWAM-Joint + RAS & $0.75$ & 81.93 & \underline{75.34} & \textbf{65.42} & 64.71 & \underline{71.68} \\
\midrule
FastWAM-IDM & $-$ & 82.14 & 72.40 & 64.49 & \underline{66.06} & 71.10 \\
FastWAM-IDM + RAS & $0.75$ & \textbf{85.30} & 74.82 & \underline{65.26} & \textbf{68.24} & \textbf{73.21} \\
\midrule
MaskWAM & $-$ & 76.31 & \textbf{79.31} & 51.37 & 63.08 & 67.30 \\
\bottomrule
\end{tabular*}
\end{table*}

%% file: data/libero_plus_difficulty_full.tex
\begin{table*}[t]
\centering\footnotesize
\caption{\textbf{Complete LIBERO-Plus difficulty breakdown.} Each cell gives SR (\%) and successful/completed episodes. Unlabelled episodes contribute to overall SR but not to the difficulty curve.}
\label{tab:libero-plus-difficulty-full}
\setlength{\tabcolsep}{4pt}
\begin{tabular}{lrrrrrr}\toprule
Model & Level 1 & Level 2 & Level 3 & Level 4 & Level 5 & Unlabelled \\ \midrule
Fast-WAM & \shortstack{68.25\\{\scriptsize 1122/1644}} & \shortstack{58.31\\{\scriptsize 1284/2202}} & \shortstack{52.24\\{\scriptsize 1094/2094}} & \shortstack{44.70\\{\scriptsize 843/1886}} & \shortstack{28.91\\{\scriptsize 602/2082}} & \shortstack{78.51\\{\scriptsize 95/121}} \\
$\alpha_{\mathrm{reg}}=0$ & \shortstack{67.15\\{\scriptsize 1104/1644}} & \shortstack{58.76\\{\scriptsize 1294/2202}} & \shortstack{52.72\\{\scriptsize 1104/2094}} & \shortstack{44.54\\{\scriptsize 840/1886}} & \shortstack{31.54\\{\scriptsize 657/2083}} & \shortstack{\textbf{93.39}\\{\scriptsize 113/121}} \\
$\alpha_{\mathrm{reg}}=0.25$ & \shortstack{71.53\\{\scriptsize 1176/1644}} & \shortstack{64.12\\{\scriptsize 1412/2202}} & \shortstack{57.07\\{\scriptsize 1195/2094}} & \shortstack{50.69\\{\scriptsize 956/1886}} & \shortstack{36.10\\{\scriptsize 752/2083}} & \shortstack{78.51\\{\scriptsize 95/121}} \\
$\alpha_{\mathrm{reg}}=0.5$ & \shortstack{70.80\\{\scriptsize 1164/1644}} & \shortstack{61.26\\{\scriptsize 1349/2202}} & \shortstack{56.78\\{\scriptsize 1189/2094}} & \shortstack{48.89\\{\scriptsize 922/1886}} & \shortstack{33.46\\{\scriptsize 697/2083}} & \shortstack{80.17\\{\scriptsize 97/121}} \\
$\alpha_{\mathrm{reg}}=0.75$ & \shortstack{\underline{75.43}\\{\scriptsize 1240/1644}} & \shortstack{\underline{64.94}\\{\scriptsize 1430/2202}} & \shortstack{\textbf{60.84}\\{\scriptsize 1274/2094}} & \shortstack{\underline{53.55}\\{\scriptsize 1010/1886}} & \shortstack{\textbf{39.37}\\{\scriptsize 820/2083}} & \shortstack{\underline{91.74}\\{\scriptsize 111/121}} \\
$\alpha_{\mathrm{reg}}=1$ & \shortstack{\textbf{76.46}\\{\scriptsize 1257/1644}} & \shortstack{\textbf{67.39}\\{\scriptsize 1484/2202}} & \shortstack{\underline{59.55}\\{\scriptsize 1247/2094}} & \shortstack{\textbf{55.83}\\{\scriptsize 1053/1886}} & \shortstack{\underline{38.84}\\{\scriptsize 809/2083}} & \shortstack{84.30\\{\scriptsize 102/121}} \\
\bottomrule\end{tabular}
\end{table*}

%% file: data/libero_standard_latest.tex
\begin{table*}[t]
\centering\small
\caption{\textbf{Standard LIBERO success rates for ten checkpoints.} SR (\%) on the same 40 tasks and 50 initial states per task (2,000 episodes per row), with action shift $1$ and ten denoising steps. Joint/IDM + RAS use $\alpha_{\mathrm{reg}}=0.75$.}
\label{tab:libero-standard}
\begin{tabular*}{\textwidth}{@{\extracolsep{\fill}}llrrrrr@{}}
\toprule
Model & $\alpha_{\mathrm{reg}}$ & Spatial & Object & Goal & Long & Overall \\
\midrule
Fast-WAM & $-$ & 95.80 & 99.20 & 96.60 & 93.20 & 96.20 \\
RAS-WAM & $0$ & 96.20 & 99.40 & 96.60 & 95.20 & 96.85 \\
RAS-WAM & $0.25$ & 97.40 & 99.20 & 97.80 & 94.00 & 97.10 \\
RAS-WAM & $0.5$ & 98.20 & \underline{99.60} & 96.60 & 94.00 & 97.10 \\
RAS-WAM & $0.75$ & 97.80 & 99.40 & 97.60 & 93.60 & 97.10 \\
RAS-WAM & $1$ & \underline{98.80} & 98.80 & 96.80 & 95.00 & 97.35 \\
\midrule
FastWAM-Joint & $-$ & \underline{98.80} & 99.20 & 97.80 & 97.00 & 98.20 \\
FastWAM-Joint + RAS & $0.75$ & \textbf{99.00} & 99.40 & \underline{98.40} & 96.80 & 98.40 \\
\midrule
FastWAM-IDM & $-$ & 98.40 & 99.40 & \textbf{98.60} & \textbf{97.80} & \textbf{98.55} \\
FastWAM-IDM + RAS & $0.75$ & \underline{98.80} & \textbf{99.80} & 98.00 & \underline{97.40} & \underline{98.50} \\
\bottomrule
\end{tabular*}
\end{table*}

%% file: data/robotwin_five_tasks_full.tex
\begin{table}[t]
\centering\footnotesize
\caption{\textbf{Complete RoboTwin regional-weight sweep.} SR (\%) on five tasks; 100 episodes per task/model.}
\label{tab:robotwin-five-tasks-full}
\setlength{\tabcolsep}{2.5pt}
\begin{tabular*}{\columnwidth}{@{\extracolsep{\fill}}lrrrrrr@{}}\toprule
Task & Baseline & $0$ & $0.25$ & $0.5$ & $0.75$ & $1$ \\ \midrule
Move stapler to pad & 55 & 40 & \underline{63} & 61 & \textbf{65} & 49 \\
Beat block with hammer & 80 & 83 & \underline{86} & 82 & \textbf{88} & 79 \\
Click bell & 95 & 94 & 95 & \textbf{100} & 95 & \underline{97} \\
Open microwave & 92 & 89 & 90 & \underline{95} & \textbf{96} & \underline{95} \\
Put bottles in dustbin & \underline{89} & 87 & 87 & \textbf{91} & \underline{89} & \textbf{91} \\
\midrule
Mean & 82.20 & 78.60 & 84.20 & \underline{85.80} & \textbf{86.60} & 82.20 \\
\bottomrule\end{tabular*}
\end{table}

%% file: data/inference_efficiency_full.tex
\begin{table}[t]
\centering\footnotesize
\caption{\textbf{Individual checkpoint inference costs.} TFLOPs/call, mean$\pm$sample SD latency and pooled calls/s; 20 inputs per checkpoint. MaskWAM uses its official released checkpoint and configuration.}
\label{tab:inference-efficiency-full}
\setlength{\tabcolsep}{2.5pt}
\begin{tabular}{@{}lcrrr@{}}\toprule
Model & $\alpha_{\mathrm{reg}}$ & TFLOPs & ms & Hz \\ \midrule
Fast-WAM & -- & \textbf{3.74} & 266.9$\pm$7.7 & 3.75 \\
MaskWAM~\cite{yu2026maskwam} & -- & \underline{13.87} & 672.4$\pm$5.9 & 1.49 \\
FastWAM-Joint & -- & 30.67 & 491.2$\pm$2.5 & 2.04 \\
FastWAM-Joint + RAS & 0.75 & 30.67 & 489.1$\pm$1.9 & 2.04 \\
FastWAM-IDM & -- & 33.43 & 662.0$\pm$7.1 & 1.51 \\
FastWAM-IDM + RAS & 0.75 & 33.43 & 662.7$\pm$7.3 & 1.51 \\
\method & 0 & \textbf{3.74} & 275.2$\pm$5.2 & 3.63 \\
\method & 0.25 & \textbf{3.74} & 264.3$\pm$4.9 & 3.78 \\
\method & 0.5 & \textbf{3.74} & \underline{256.4}$\pm$4.2 & \underline{3.90} \\
\method & 0.75 & \textbf{3.74} & \textbf{254.6}$\pm$6.0 & \textbf{3.93} \\
\method & 1 & \textbf{3.74} & 270.3$\pm$5.2 & 3.70 \\
\bottomrule\end{tabular}
\end{table}

%% file: sec/appendix_video.tex
\section{Future-Video Fidelity under Regional Supervision}
\label{sec:video-diagnostics}
\input{data/video_quality_compact_supp}

We evaluate how regional supervision affects whole-frame, task-region, and background future prediction quality, complementing the main ablation in \cref{tab:regional-ablation}.

\subsection{Checkpoints and Paired Prediction Protocol}
\label{sec:video-protocol}
We compare official Fast-WAM and five regional weights, using the same six Context checkpoints as the attention diagnostics.
The evaluation panel contains 400 clips from LIBERO training demonstrations: ten distinct episodes for each of forty tasks, selected with seed 42.
Each model receives identical initial images, task prompts, proprioception, and per-clip sampling seeds.
We generate open-loop video predictions from the current observation without future-image or action conditioning; deployed control does not generate future video.

Each clip contains nine frames at offsets $0,4,\ldots,32$ of a 20\,Hz demonstration, covering 1.6\,s, with two $224\times224$ camera views scored independently using ten sampling steps.
Frame-wise metrics score the eight future frames, whereas FVD uses all nine stored frames as detailed below.
All metrics are computed on the original RGB arrays before video compression.

\subsection{Metrics and Aggregation}
\label{sec:video-metrics}
We use SSIM~\cite{wang2004ssim} and LPIPS~\cite{zhang2018perceptual} to evaluate frame-level visual quality, and FVD~\cite{unterthiner2018fvd} to evaluate distributional video quality (\cref{tab:video-full-compact}).
Whole-frame LPIPS averages the scalar perceptual distance across cameras and frames.

\paragraph{Fr\'echet Video Distance.}
We compute FVD separately for each camera over the same 400 generated and reference clips, then average the two distances.
Inputs are the original $224\times224$ RGB arrays scaled to $[-1,1]$, with no resizing or temporal resampling.
Because the encoder requires nine frames, FVD includes the conditioned first frame, whereas SSIM and LPIPS score future frames only.
FVD summarizes the distribution of these short training clips and depends on sample size; all settings use the same 400-clip panel.

\paragraph{Regional attribution.}
Task and background masks use labels 255 and 0, respectively; label 128 is uncertain and excluded from regional metrics, while whole-frame scores include all pixels.
Regional SSIM averages valid window centers, and regional LPIPS attributes the full-image interpolated spatial distance map to each region, retaining context through receptive fields that can cross region boundaries.
Within each clip, regional LPIPS pools cameras and frames by pixel coverage and SSIM uses valid window-center counts; we then average equally over the 400 clips (assigning zero weight to empty camera-regions).
Across the evaluated future pixels, task and background masks cover approximately 16.8\% and 77.9\%, with the remainder marked uncertain.

%% file: data/video_quality_compact_supp.tex
\begin{table*}[t]
\centering\footnotesize
\caption{\textbf{Full future-video fidelity metrics across all six context-based settings.}
SSIM and LPIPS score the eight future frames for whole-frame (Whole), task-region (Task), and background (BG) regions; FVD compares 400 generated and reference clips per camera using all nine stored frames.
Bold/underline mark best/second-best values.}
\label{tab:video-full-compact}
\setlength{\tabcolsep}{3pt}
\begin{tabular*}{\textwidth}{@{\extracolsep{\fill}}lc*{9}{r}@{}}
\toprule
 & & \multicolumn{3}{c}{SSIM $\uparrow$} & \multicolumn{3}{c}{LPIPS $\downarrow$} & \multicolumn{3}{c}{FVD $\downarrow$} \\
\cmidrule(lr){3-5}\cmidrule(lr){6-8}\cmidrule(lr){9-11}
Model & $\alpha_{\mathrm{reg}}$ & Whole & Task & BG & Whole & Task & BG & Main & Wrist & Mean \\
\midrule
Fast-WAM & -- & 0.875 & 0.736 & \underline{0.917} & \underline{0.0493} & 0.0695 & \underline{0.0432} & 26.37 & \underline{36.10} & \underline{31.23} \\
\midrule
 & 0 & 0.863 & 0.680 & 0.916 & 0.0551 & 0.0881 & 0.0458 & 30.42 & 38.61 & 34.52 \\
 & 0.25 & \textbf{0.880} & 0.753 & \textbf{0.920} & \textbf{0.0470} & \underline{0.0650} & \textbf{0.0413} & \textbf{23.75} & \textbf{35.79} & \textbf{29.77} \\
\method & 0.5 & \underline{0.877} & \textbf{0.761} & 0.915 & 0.0496 & \textbf{0.0639} & 0.0446 & \underline{25.14} & 38.15 & 31.64 \\
 & 0.75 & 0.871 & \underline{0.758} & 0.908 & 0.0547 & 0.0653 & 0.0502 & 27.66 & 45.48 & 36.57 \\
 & 1 & 0.847 & 0.754 & 0.879 & 0.0880 & 0.0686 & 0.0911 & 428.30 & 59.80 & 244.05 \\
\bottomrule
\end{tabular*}
\end{table*}

%% file: sec/appendix_video_examples.tex
\section{Qualitative Future-Video Comparisons}
\label{sec:video-qualitative}

The qualitative examples in \cref{fig:video-example-1,fig:video-example-2,fig:video-example-3} visualize how future prediction quality varies across task regions and background under regional supervision (\cref{sec:video-diagnostics}).
Each figure compares ground truth, official Fast-WAM, and all five regional weights across both cameras at matched future times of 0.4, 1.0, and 1.6\,s, rendered directly from the original RGB arrays under common display settings.

\paragraph{Task-region and background appearance.}
The cabinet-drawer clip in \cref{fig:video-example-2} (also shown in \cref{fig:video-main}) highlights this trade-off: weights up to $0.75$ produce visually coherent frames without conspicuous background artifacts, whereas $1$ introduces blurred patches and dark spots in the lower main-view background.

\paragraph{Example selection.}
The first two examples (\cref{fig:video-example-1,fig:video-example-2}) illustrate pronounced task-versus-background trade-offs.
Among main-camera clips with more than 5\% task coverage exhibiting both lower task-region LPIPS and higher background LPIPS than official Fast-WAM, we rank clips by the sum of task-region improvement and background error increase averaged over all eight future frames, selecting the highest-ranked distinct clips for $\alpha_{\mathrm{reg}}=1$ (\cref{fig:video-example-1}) and $0.75$ (\cref{fig:video-example-2}).
The third example (\cref{fig:video-example-3}) lies near the median task-region LPIPS difference for $1$, providing a contrasting reference case.

\input{data/video_quality_examples}

%% file: data/video_quality_examples.tex
\begin{figure*}[p]
\centering
\includegraphics[width=0.88\textwidth]{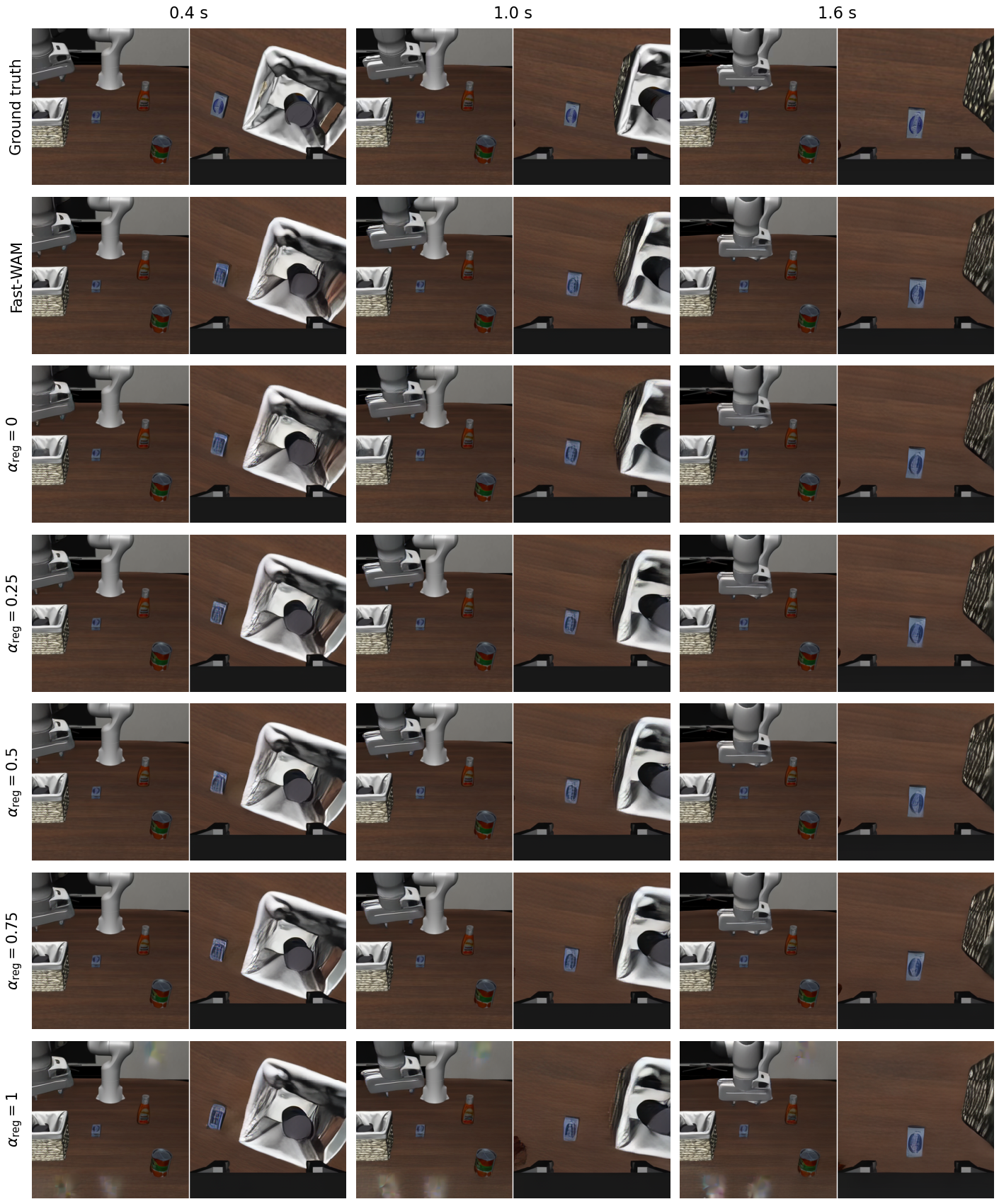}
\caption{\textbf{High-contrast trade-off example.} Task: ``put both the alphabet soup and the cream cheese box in the basket.'' Rows show ground truth, official Fast-WAM and every regional weight; each time point contains both cameras.}
\label{fig:video-example-1}
\end{figure*}
\begin{figure*}[p]
\centering
\includegraphics[width=0.88\textwidth]{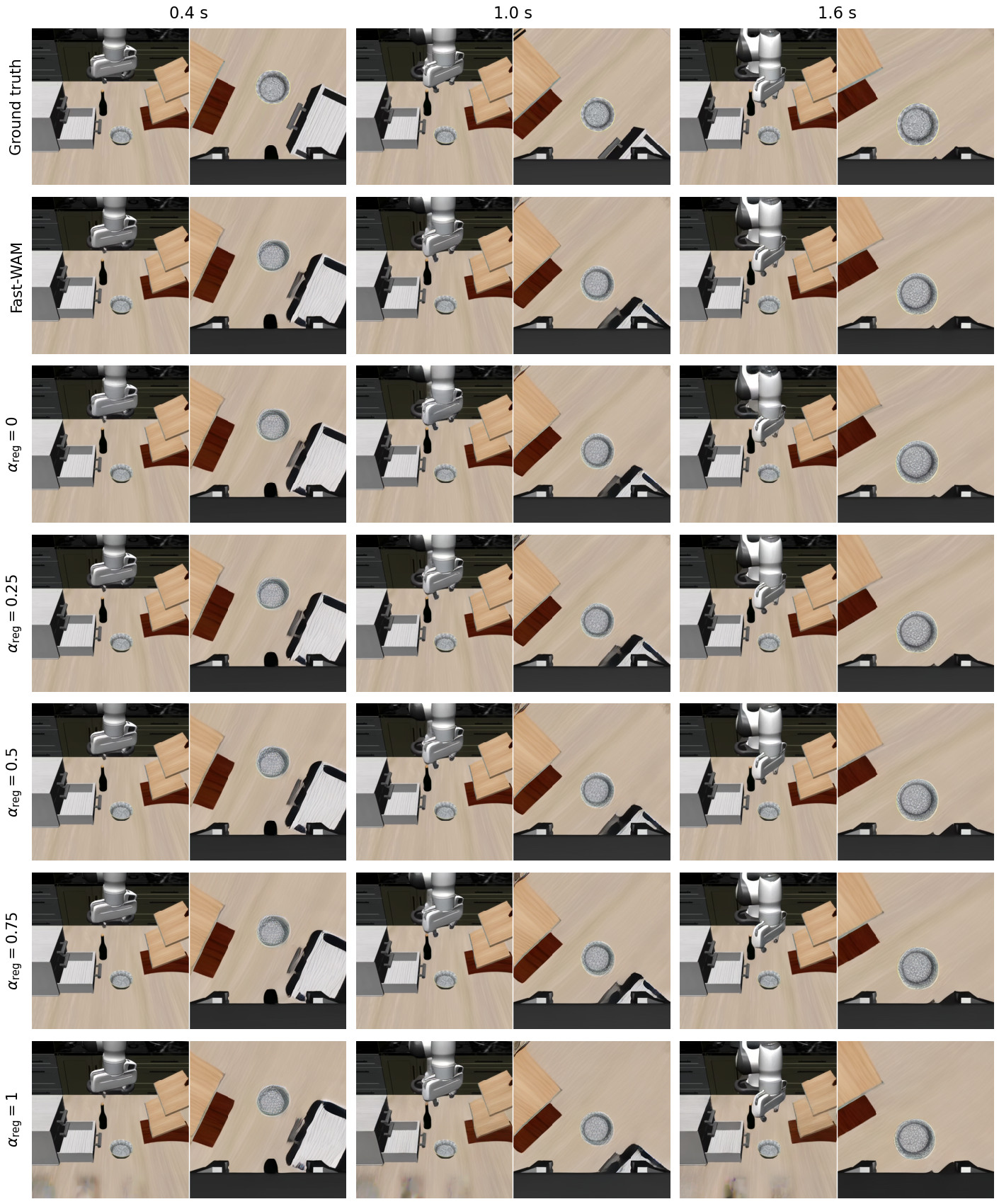}
\caption{\textbf{High-contrast trade-off example.} Task: ``put the black bowl in the bottom drawer of the cabinet and close it.'' Rows show ground truth, official Fast-WAM and every regional weight; each time point contains both cameras.}
\label{fig:video-example-2}
\end{figure*}
\begin{figure*}[p]
\centering
\includegraphics[width=0.88\textwidth]{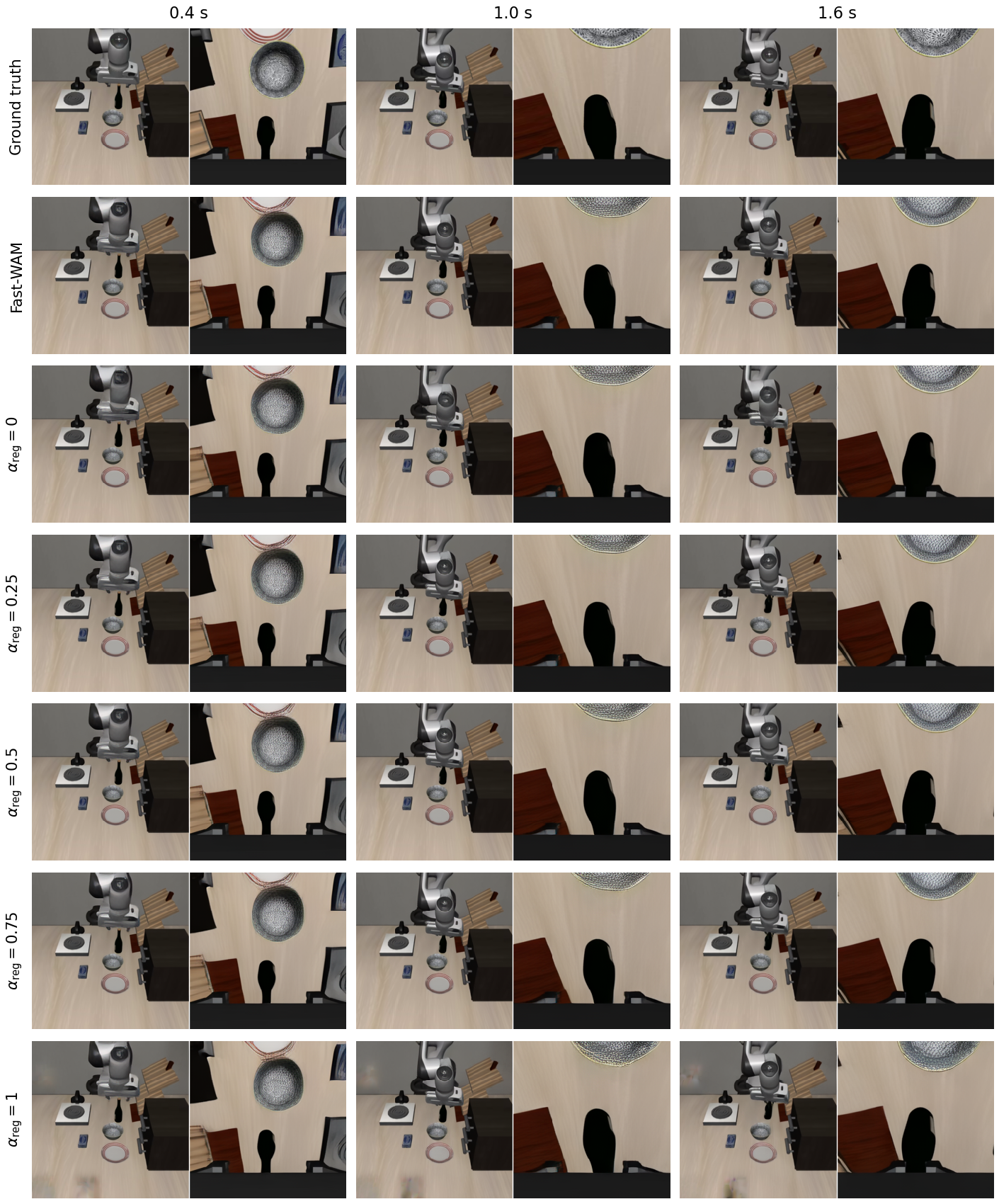}
\caption{\textbf{Example near the median task-region difference.} Task: ``put the wine bottle on top of the cabinet.'' Rows show ground truth, official Fast-WAM and every regional weight; each time point contains both cameras.}
\label{fig:video-example-3}
\end{figure*}

%% file: sec/appendix_attention.tex
\section{Attention Diagnostics}
\label{sec:attention-appendix}

\subsection{Inputs and Attention Recording}
We examine how regional supervision changes visual attention using the same six Context checkpoints and 400 training-demonstration clips as the video diagnostics.
For every clip we record the direct attention from 32 action queries to first-frame visual keys over all 30 layers, 24 heads and ten action-denoising steps.
Task masks provide labels for this analysis.

\emph{Standard inference} follows each model's normal 10-step action-denoising rollout.
\emph{Fixed-input} mode is an auxiliary control that feeds the same noised ground-truth action chunks at every denoising step across all models, removing the influence of diverging model-generated action trajectories so that attention differences reflect only the learned models themselves.

Pixel masks are average-pooled onto the visual token grid to obtain fractional task, background, and uncertain coverage at token resolution.

\subsection{Region Metrics and Aggregation}
Let $a_j$ be attention to visual key $j$ after averaging all heads and action queries within one layer and denoising step.
Let $r_j,b_j$ be its task and background coverage fractions.
We define
\begin{equation}
\begin{aligned}
M_V&=\sum_{j\in\mathcal V}a_j,\\
P_R&=\frac{\sum_j r_j a_j}{\sum_j(r_j+b_j)a_j},\\
f_R&=\frac{\sum_jr_j}{\sum_j(r_j+b_j)},\qquad
E_R=\frac{P_R}{f_R}.
\end{aligned}
\end{equation}
The denominator of the original self-attention includes action keys; the separate text/proprioception cross-attention is not included in $M_V$.
Uncertain coverage is excluded from $P_R,f_R$.
We compute ratios within each layer/step, then average over layers, steps and clips.
Uniform attention over valid spatial locations has $E_R=1$.
The first-frame task fraction averages approximately 16.32\%.

\Cref{tab:attention-full} reports both input modes; \cref{tab:attention-paired} gives differences against the official release.

\input{data/attention_summary}
\input{data/attention_paired}
For each comparison, we average paired differences within each task and bootstrap forty task clusters 10,000 times with seed 42.
The 95\% intervals describe task variation for the fixed checkpoints and inference seed, without multiple-comparison adjustment.
Twelve clips have no valid task area in the wrist view; the relevant per-camera ratios omit those cases, while both-camera metrics retain all 400 clips.

At the default weight $0.75$, task share rises by 1.318\,pp, with increases in 345/400 clips; at $1$, the gain is 0.760\,pp with increases in 289/400 clips.
The nearly identical fixed-input changes show that this redistribution persists under matched action inputs.
These gains describe relative allocation within visual attention; total visual mass $M_V$ is reported separately in \cref{tab:attention-full}.

\subsection{Camera Decomposition}
For camera $c$, let $p_c$ be its task share and $w_c$ its fraction of valid visual attention, so that $P_R=\sum_c w_c p_c$.
Relative to official Fast-WAM ($b$), the change in pooled task share for model $m$ decomposes symmetrically as
\begin{equation}
\begin{aligned}
\Delta P_R
={}&\sum_c \frac{w_{m,c}+w_{b,c}}{2}(p_{m,c}-p_{b,c})\\
&+\sum_c \frac{p_{m,c}+p_{b,c}}{2}(w_{m,c}-w_{b,c}),
\end{aligned}
\end{equation}
computed per layer, denoising step, and clip before averaging.
The first term measures within-camera selectivity, and the second measures camera allocation.
As reported in \cref{tab:attention-camera}, $\alpha_{\mathrm{reg}}=0.75$ yields positive contributions from both terms ($+0.565$\,pp within cameras and $+0.753$\,pp from allocation), whereas $\alpha_{\mathrm{reg}}=1$ combines a negative within-camera term ($-0.257$\,pp) with a larger allocation shift ($+1.016$\,pp).

\input{data/attention_camera}

\subsection{Main-Paper Qualitative Example}
\label{sec:attention-examples}
To select the illustrative clip in \cref{fig:attention-main}, we first restrict the 400-clip panel to the 12 clips with no automatic annotation flags in either camera view at the anchor frame and visually verify mask alignment.
Within this screened pool, we select the clip maximizing
\begin{equation}
\min_{c\in\{\mathrm{main,wrist}\},\,m\in\{0.75,1\}}
\bigl[p_{R,c}^{m}(i)-p_{R,c}^{\mathrm{FW}}(i)\bigr],
\end{equation}
breaking ties by clip ID, where $p_{R,c}$ is the standard-inference task share conditional on camera $c$.

To isolate spatial selectivity from camera allocation in \cref{fig:attention-main}, we normalize valid visual attention within each camera, layer, and denoising step after averaging heads and action queries:
\begin{equation}
 q_{j,c}=\frac{a_j(r_j+b_j)}{\sum_{k\in\mathcal V_c}a_k(r_k+b_k)},
 \quad j\in\mathcal V_c,
\end{equation}
and average over layers and steps to obtain $\bar q_{j,c}$, with corresponding per-camera task share $p_{R,c}=\sum_{j\in\mathcal V_c}\bar q_{j,c}r_j/(r_j+b_j)$ (zero when valid coverage is zero).
\Cref{fig:attention-main} displays signed differences $100(\bar q_{j,c}^{m}-\bar q_{j,c}^{\mathrm{FW}})$ (pp per visual key) on a shared symmetric color scale clipped at the pooled 95th absolute percentile ($\pm1.493$\,pp, with arrows marking saturation), while reported $\Delta p_R$ values use unclipped scores.
\Cref{fig:attention-selected-full} provides the corresponding absolute attention maps $100\bar q_{j,c}$ across all six settings and both input modes.

\input{data/attention_main_example}

%% file: data/attention_summary.tex
\begin{table*}[t]
\centering\small
\caption{\textbf{Action-to-visual attention for all six Context settings.} Means over 400 paired training clips. $M_V$ is total attention to first-frame visual keys, $P_R$ is the task share of valid visual attention, and $E_R$ is area-normalized task enrichment. Fixed-input diagnostics use identical noised ground-truth actions.}
\label{tab:attention-full}
\begin{tabular}{lrrrrrr}\toprule
& \multicolumn{3}{c}{Standard inference} & \multicolumn{3}{c}{Fixed-input diagnostic} \\
\cmidrule(lr){2-4}\cmidrule(lr){5-7}
Model & $M_V$ (\%) & $P_R$ (\%) & $E_R$ & $M_V$ (\%) & $P_R$ (\%) & $E_R$ \\ \midrule
Fast-WAM & 81.62 & 20.91 & 1.320 & 81.61 & 20.91 & 1.320 \\
$\alpha_{\mathrm{reg}}=0$ & 73.63 & 21.40 & 1.354 & 73.62 & 21.40 & 1.354 \\
$\alpha_{\mathrm{reg}}=0.25$ & 75.45 & 21.57 & 1.379 & 75.45 & 21.57 & 1.379 \\
$\alpha_{\mathrm{reg}}=0.5$ & 75.39 & 22.01 & 1.412 & 75.38 & 22.01 & 1.412 \\
$\alpha_{\mathrm{reg}}=0.75$ & 75.92 & 22.23 & 1.430 & 75.91 & 22.23 & 1.430 \\
$\alpha_{\mathrm{reg}}=1$ & 76.70 & 21.67 & 1.394 & 76.69 & 21.67 & 1.394 \\
\bottomrule\end{tabular}
\end{table*}

%% file: data/attention_paired.tex
\begin{table*}[t]
\centering\small
\caption{\textbf{Paired task-share changes against official Fast-WAM.} Entries are percentage-point differences and 95\% task-cluster bootstrap intervals (10,000 resamples). These intervals condition on the checkpoints and inference seed, not training randomness.}
\label{tab:attention-paired}
\begin{tabular}{lrrr}\toprule
Target & Standard $\Delta P_R$ (pp) & Fixed-input $\Delta P_R$ (pp) & Standard increases / 400 \\ \midrule
$\alpha_{\mathrm{reg}}=0$ & +0.490 [+0.325, +0.661] & +0.490 [+0.324, +0.661] & 268 \\
$\alpha_{\mathrm{reg}}=0.25$ & +0.658 [+0.306, +1.030] & +0.659 [+0.307, +1.030] & 271 \\
$\alpha_{\mathrm{reg}}=0.5$ & +1.099 [+0.908, +1.284] & +1.099 [+0.908, +1.283] & 335 \\
$\alpha_{\mathrm{reg}}=0.75$ & +1.318 [+1.056, +1.561] & +1.318 [+1.056, +1.560] & 345 \\
$\alpha_{\mathrm{reg}}=1$ & +0.760 [+0.513, +0.985] & +0.760 [+0.513, +0.986] & 289 \\
\bottomrule\end{tabular}
\end{table*}

%% file: data/attention_camera.tex
\begin{table*}[t]
\centering\footnotesize
\caption{\textbf{Camera decomposition relative to official Fast-WAM.} Task-share differences (pp) decompose exactly into within-camera selectivity and camera-allocation terms before averaging. Brackets give task-cluster intervals. This is a descriptive decomposition.}
\label{tab:attention-camera}
\begin{tabular}{llrrr}\toprule
Model & Mode & Total & Within camera & Camera allocation \\ \midrule
$\alpha_{\mathrm{reg}}=0.75$ & Standard & +1.318 [+1.056, +1.561] & +0.565 [+0.358, +0.759] & +0.753 [+0.613, +0.890] \\
$\alpha_{\mathrm{reg}}=0.75$ & Fixed input & +1.318 [+1.056, +1.560] & +0.564 [+0.358, +0.758] & +0.753 [+0.613, +0.890] \\
$\alpha_{\mathrm{reg}}=1$ & Standard & +0.760 [+0.513, +0.985] & -0.257 [-0.453, -0.061] & +1.016 [+0.823, +1.201] \\
$\alpha_{\mathrm{reg}}=1$ & Fixed input & +0.760 [+0.513, +0.986] & -0.256 [-0.453, -0.061] & +1.017 [+0.823, +1.201] \\
\bottomrule\end{tabular}
\end{table*}

%% file: data/attention_main_example.tex
\begin{figure*}[tp]
\centering
\includegraphics[width=\textwidth]{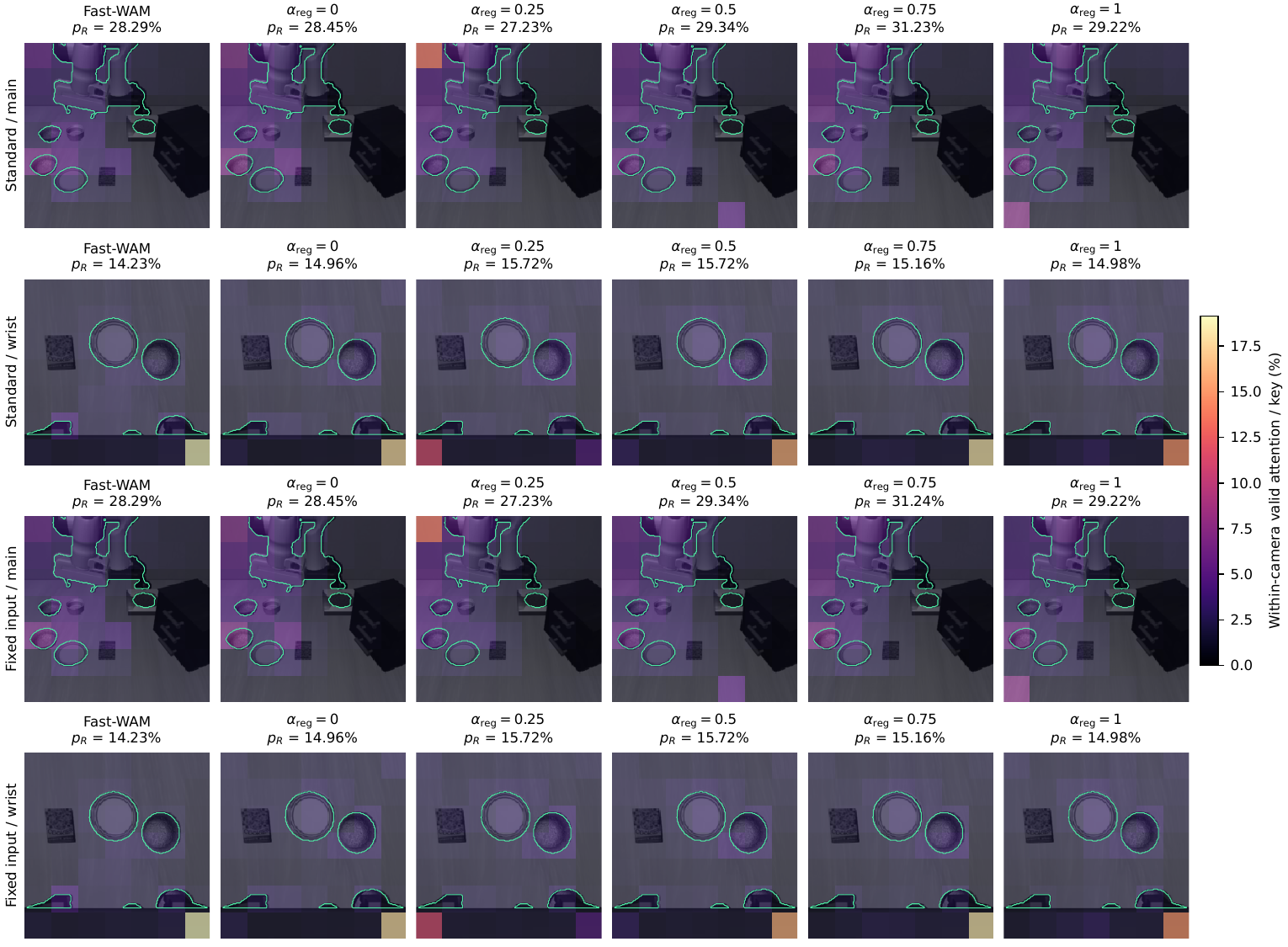}
\caption{\textbf{Absolute attention maps for the main-paper example.}
All six settings and both input modes share a linear scale. Maps normalize within each camera and layer/step before averaging; panel labels report the corresponding per-camera task share $p_R$ (\cref{sec:attention-examples}).}
\label{fig:attention-selected-full}
\end{figure*}